\documentclass[10pt,twocolumn,letterpaper]{article}
\usepackage[T1,OT1]{fontenc}
\usepackage[pagenumbers]{cvpr}
\usepackage{microtype}
\usepackage{array}
\usepackage{tabularx}
\usepackage{placeins}

\providecommand{\method}{SCOPE}

\providecommand{\QData}{\ensuremath{\mathrm{Q4B}_{\mathrm{Data}}}}

\definecolor{cvprblue}{rgb}{0.21,0.49,0.74}
\usepackage[breaklinks,colorlinks,allcolors=cvprblue]{hyperref}
\newcommand{\papercite}[1]{\cite{#1}}
\hypersetup{
  pdftitle={SCOPE: Support-Conditioned Planning for Efficient Image Editing},
  pdfauthor={Mohammad Morsali, Sergio Escalera, Meysam Madadi},
  pdfsubject={Preprint}
}

\title{SCOPE: Support-Conditioned Planning for Efficient Image Editing}
\author{%
  Mohammad Morsali\textsuperscript{1}\qquad
  Sergio Escalera\textsuperscript{2}\qquad
  Meysam Madadi\textsuperscript{2}\\[0.6em]
  {\normalsize\textsuperscript{1}\,Universitat Polit\`ecnica de Catalunya -- BarcelonaTech, Barcelona, Spain}\\[0.25em]
  {\normalsize\textsuperscript{2}\,University of Barcelona, Barcelona, Spain}\\[0.55em]
  {\small
    \href{mailto:mohammad.morsali@estudiantat.upc.edu}{\nolinkurl{mohammad.morsali@estudiantat.upc.edu}}\quad
    \href{mailto:sescalera@ub.edu}{\nolinkurl{sescalera@ub.edu}}\quad
    \href{mailto:mmadadi@ub.edu}{\nolinkurl{mmadadi@ub.edu}}%
  }%
}

\begin{document}
\maketitle

\begin{abstract}
Instruction-based image editors repeatedly process the full image during generation, even when an instruction affects only a small region. Existing region-aware accelerators identify unchanged regions from intermediate denoising estimates, incurring several dense steps before regional computation can begin. We instead predict edit support before denoising using a compact vision–language planner trained with edit-support supervision and a localization reward. We project the predicted regions onto the editor's token grid. For eligible local edits, our schedule begins regional execution after two initial dense steps and uses two full-context refreshes to limit transport drift. Without modifying the editor weights, Support-Conditioned Planning for Efficient Image Editing (\method) achieves end-to-end speedups of 3.27×, 3.02×, and 2.65× over dense Step1X-Edit, Qwen-Image-Edit, and FLUX.1 Kontext, respectively, with visual-conditioning token pruning (VTP) on the first two editors. Compared with native RegionE, \method\ achieves speedups of 1.35×, 1.40×, and 1.08×, with a measurable output-fidelity trade-off.
\par\smallskip\noindent
{\normalfont\textbf{Project page:}\enspace
\href{https://mmdmorsali.github.io/SCOPE/\#top}{\nolinkurl{mmdmorsali.github.io/SCOPE/}}}
\end{abstract}

\section{Introduction}
\label{sec:intro}

Instruction-based image editing (IIE) has rapidly evolved from task-specific
manipulation pipelines toward general-purpose multimodal generative models
capable of performing diverse edits from natural-language
instructions~\cite{step1xedit,fluxkontext,qwenimage}. Despite this progress in
editing quality and generality, efficient inference remains challenging.
Diffusion Transformers (DiTs)~\cite{peebles2023dit} repeatedly process long
token sequences, made of the noisy target and a full copy of the reference
image, across many denoising steps, which makes high-resolution editing
computationally expensive.

\begin{figure}[t]
    \centering
    \includegraphics[width=1.0\linewidth]{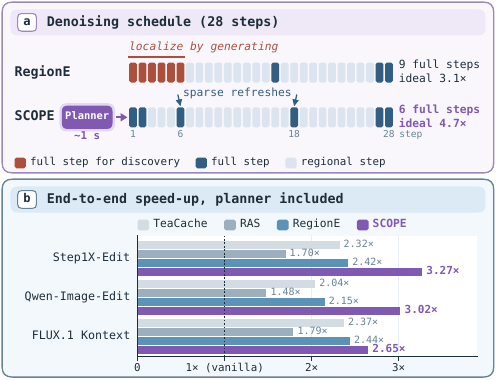}
\caption{\textbf{Plan first, then denoise.}
(a) SCOPE predicts edit support before denoising and uses six full-context
steps for eligible local edits. Native
RegionE~\cite{chen2025regioneadaptiveregionawaregeneration} uses nine.
The ideal speedups are schedule ceilings of $28/K$ for $K$ full-context
steps.
(b) Bars show mean vanilla latency divided by mean total latency on the
full benchmarks in \cref{tab:editing_benchmark}. The SCOPE outperforms SOTA and shows 2.65-3.27$\times$ speedup over vanilla model.}
    \label{fig:first_page_comparison}
\end{figure}

Existing acceleration methods address this cost through model compression,
shorter sampling trajectories, or computational reuse. Distillation and
consistency-based training reduce the number of sampling
steps~\cite{salimans2022progressive,song2023consistency,luo2023lcm}, and a
learned, edit-conditioned noise initialization lets an editor converge in a
few steps~\cite{ma2026instaedit}. Structural pruning reduces the cost of the
denoiser~\cite{fang2023diffpruning}. These approaches require additional
optimization of the editor. Feature-caching methods instead reuse intermediate
representations across
steps~\cite{ma2024deepcache,selvaraju2024fora,chen2024deltadit,liu2025teacache,zou2025toca},
and reference-side methods reuse or compress the conditioning stream, for
example by deciding when cached reference states must be
refreshed~\cite{tang2026refadaptdit,tan2026ominicontrol2}.
In all of these, every spatial position of the image is treated alike.

Yet typical editing requests, such as object replacement, change only a small
fraction of the image, while every step spends the same computation on the
preserved background as on the edited object. Recent works exploit this
redundancy by skipping or simplifying computation on unedited
tokens~\cite{chen2025regioneadaptiveregionawaregeneration,qin2025spoteditselectiveregionediting,li2026freezeplan}.
RegionE~\cite{chen2025regioneadaptiveregionawaregeneration} observes that
unedited regions follow a curved trajectory early in sampling and a nearly
straight one in the middle, where they can be predicted in one step.
However, such methods discover \emph{where} the edit happens during
generation, and their schedules first run several full-resolution,
full-context steps. The diffusion process itself thus serves as an
expensive localizer, and these dense steps cap acceleration
(\cref{sec:full_step_bound}). Concurrent work~\cite{li2026freezeplan}
shortens this discovery phase and pairs it with step caching, but still
localizes by generating.

We argue that this ordering is backwards. \textbf{Deciding where to edit is a
perception problem, and perception is cheap compared with generation.}
Vision--language models (VLMs) are good at grounding an instruction to image
regions, and knowing the region in advance is known to improve background
preservation~\cite{xu2026maskflow}. However, mask-based editors expect the user
to supply the mask, and planning-based editors use large reasoning VLMs to
improve edit quality~\cite{qu2026replanreasoningguidedregionplanning}, adding
cost rather than removing it.

Building on RegionE~\cite{chen2025regioneadaptiveregionawaregeneration},
we introduce \method, a plan-then-denoise framework for efficient
instruction-based image editing (\cref{fig:method_overview}). RegionE
identifies edited tokens from intermediate denoising estimates after six
dense steps. Our compact vision--language planner predicts edit support
directly from the source image and instruction before sampling. We
conservatively map this support onto the editor's token grid and retain
RegionE's regional execution and caching mechanisms while redesigning its
computation schedule. For eligible local edits, the early schedule begins
regional execution after two dense steps and refreshes full context at
steps 6 and 18. The refreshes limit transport drift in unedited regions
(Figs.~\ref{fig:roi_matched_outputs} and~\ref{fig:roi_refresh_ablation}).
Including the final smoothing steps, the schedule reduces full-context
evaluations from nine to six. Under the same early schedule, the planner
partition uses less image-query work than RegionE's diffusion-derived
partition and achieves higher PSNR (\cref{sec:ablations}).

The predicted edit support governs two operations. For regional execution,
the projected support identifies which target tokens receive iterative
denoising. The remaining target tokens are transported between full-context
steps, and the edited tokens attend to cached context. For optional
ROI-protected visual-conditioning pruning in Step1X-Edit and Qwen-Image-Edit,
the same support is projected onto the visual-conditioning grid to protect
tokens over the edit region. Global, invalid, or near-full-image predictions
fall back to native RegionE. \Cref{fig:first_page_comparison} illustrates the
denoising schedules and full-benchmark speedups across all three editors.

Our contributions are:
\begin{itemize}
    \item We identify the localize-by-generating bottleneck in region-aware
          editing acceleration and move edit localization before sampling.
          The resulting partition is available before denoising and can
          guide regional execution and visual-conditioning pruning.
    \item We demonstrate that regional execution can begin after two dense
          steps when early linear transport is combined with sparse
          full-context refreshes. The refreshes reduce mean final
          outside-ROI latent RMSE by 56.2\% relative to omitting the
          intermediate refreshes.
    \item We introduce a compact vision--language planner trained with native
          edit annotations, filtered image-pair differences, and auxiliary
          grounding data. Supervised adaptation and localization-focused
          reinforcement learning achieve 0.732 union IoU with 1.18~s p95
          inference latency on held-out localization data.
    \item We extend the predicted edit support to visual-conditioning token
          pruning, achieving additional latency reductions of 2.0--3.6\%
          on two editors.
    \item We demonstrate end-to-end speedups of $3.27\times$, $3.02\times$,
          and $2.65\times$ over dense Step1X-Edit, Qwen-Image-Edit, and FLUX.1
          Kontext, respectively, including planner time and fallback cases.
          The first two results use visual-conditioning pruning
          ($3.15\times$ and $2.96\times$ with full conditioning). We also
          characterize fidelity, editing quality, and fallback behavior.
\end{itemize}

\section{Related Work}
\label{sec:related}

\paragraph{Instruction-based editing and edit localization.}
Text-guided editing has moved from attention control and
inversion~\cite{hertz2023prompttoprompt,mokady2023nulltext} to
instruction-trained generators~\cite{brooks2023instructpix2pix} and
generalist flow-matching editors~\cite{step1xedit,fluxkontext,qwenimage}.
These editors infer the edit region implicitly and regenerate the whole
canvas. Methods that make the region explicit use it to improve quality, not
speed. DiffEdit derives a mask from differences between noise
predictions~\cite{diffedit}. X-Planner, FireEdit and RePlan use multimodal
LLMs to ground an instruction to regions, and X-Planner and RePlan also
decompose complex instructions into region-level
steps~\cite{yeh2025xplanner,zhou2025fireedit,qu2026replanreasoningguidedregionplanning},
and AdaptEdit learns localization jointly with region-aware
control~\cite{cai2026editmeanregionawareadapter}. MaskFlow and LazyDiffusion
take a user mask~\cite{xu2026maskflow,nitzan2024lazydiffusiontransformerinteractive},
and HierEdit obtains regions from a low-resolution proxy
edit~\cite{hieredit}. We share their plan-then-edit structure but use the
plan for a different purpose: deciding where the editor computes. This favors
a compact, high-recall planner over a large reasoning one, since the plan
must cost less than the computation it saves.

\paragraph{Diffusion acceleration.}
Distillation and consistency training reduce the number of sampling
steps~\cite{salimans2022progressive,song2023consistency,luo2023lcm}, and
InstaEdit learns an edit-conditioned noise initialization so that an editor
converges in a few steps~\cite{ma2026instaedit}. Structural pruning reduces
the cost of each step~\cite{fang2023diffpruning}. These methods retrain or
fine-tune the model. Training-free methods instead reuse features across
steps~\cite{ma2024deepcache,selvaraju2024fora,chen2024deltadit,liu2025teacache},
cache or drop individual tokens~\cite{zou2025toca,sito}, or, as in RAS,
update only the regions the model currently attends
to~\cite{liu2026ras}. All of them decide what to skip from the model's own
activations, without knowing which region the instruction targets. They are
complementary to our approach.

\paragraph{Region-aware editing acceleration.}
Closest to our work are methods that skip computation on unedited regions.
EEdit exploits spatial locality and temporal redundancy in inversion-based
editing~\cite{eedit}. For inversion-free editors, RegionE separates edited
and unedited tokens by comparing a one-step estimate of the output with the
source after several dense
steps~\cite{chen2025regioneadaptiveregionawaregeneration}, and SpotEdit
selects stable regions with a perceptual score after initial full-token
denoising~\cite{qin2025spoteditselectiveregionediting}. Contemporaneous
FreezePlan~\cite{li2026freezeplan} decides after four full steps and
balances region freezing against step caching. All of these localize by
generating: the partition is read from the editor's own early estimates, so
the steps that produce it run at full cost. We build on RegionE's regional
execution, but take the partition from a planner before sampling and change
the schedule accordingly (\cref{sec:roi_regione}).

\paragraph{Conditioning and visual-token reduction.}
Reference-conditioned DiTs also pay for a long conditioning stream at every
step. OminiControl2 compresses and caches conditional
tokens~\cite{tan2026ominicontrol2}, and RefAdapt-DiT decides when cached
reference states must be refreshed~\cite{tang2026refadaptdit}. In VLMs,
visual-token pruning keeps tokens ranked by attention or learned
importance~\cite{visionzip,atpllava,hawk}, or the most representative
object-centric tokens~\cite{li2026objectcentricvisiontokenpruning}. CROP
first locates the region relevant to a question and compresses tokens
outside it~\cite{CROP}. We apply the same principle to the visual
conditioning of a generative editor, with the edit plan as the protected
region and OC-VTP selecting the remaining context.

\paragraph{Grounding with VLMs and reinforcement learning.}
Recent VLMs output boxes for referring and reasoning
queries~\cite{bai2025qwen25vl,bai2025qwen3vltechnicalreport}, supported by
datasets such as gRefCOCO and ReasonSeg~\cite{Liu_2023_CVPR,Lai_2024_CVPR}.
Reinforcement fine-tuning with verifiable IoU rewards, typically
GRPO~\cite{shao2024deepseekmathpushinglimitsmathematical}, further improves
grounding with little data~\cite{liu2025visualrft,shen2025vlmr1}. RePlan
also trains its planner with GRPO, but rewards image-level editing outcomes
judged by a larger VLM~\cite{qu2026replanreasoningguidedregionplanning}. We fine-tune our planner on edit-support annotations from image-editing datasets, supplemented by auxiliary grounding examples, to specialize it for instruction-based editing. Our reward targets edit support directly and adds a coverage term, because
a missed component costs correctness while excess support only costs speed.

\section{Method}
\label{sec:method}
\label{sec:implementation}

\begin{figure*}[!t]
    \centering
    \includegraphics[width=1\linewidth]{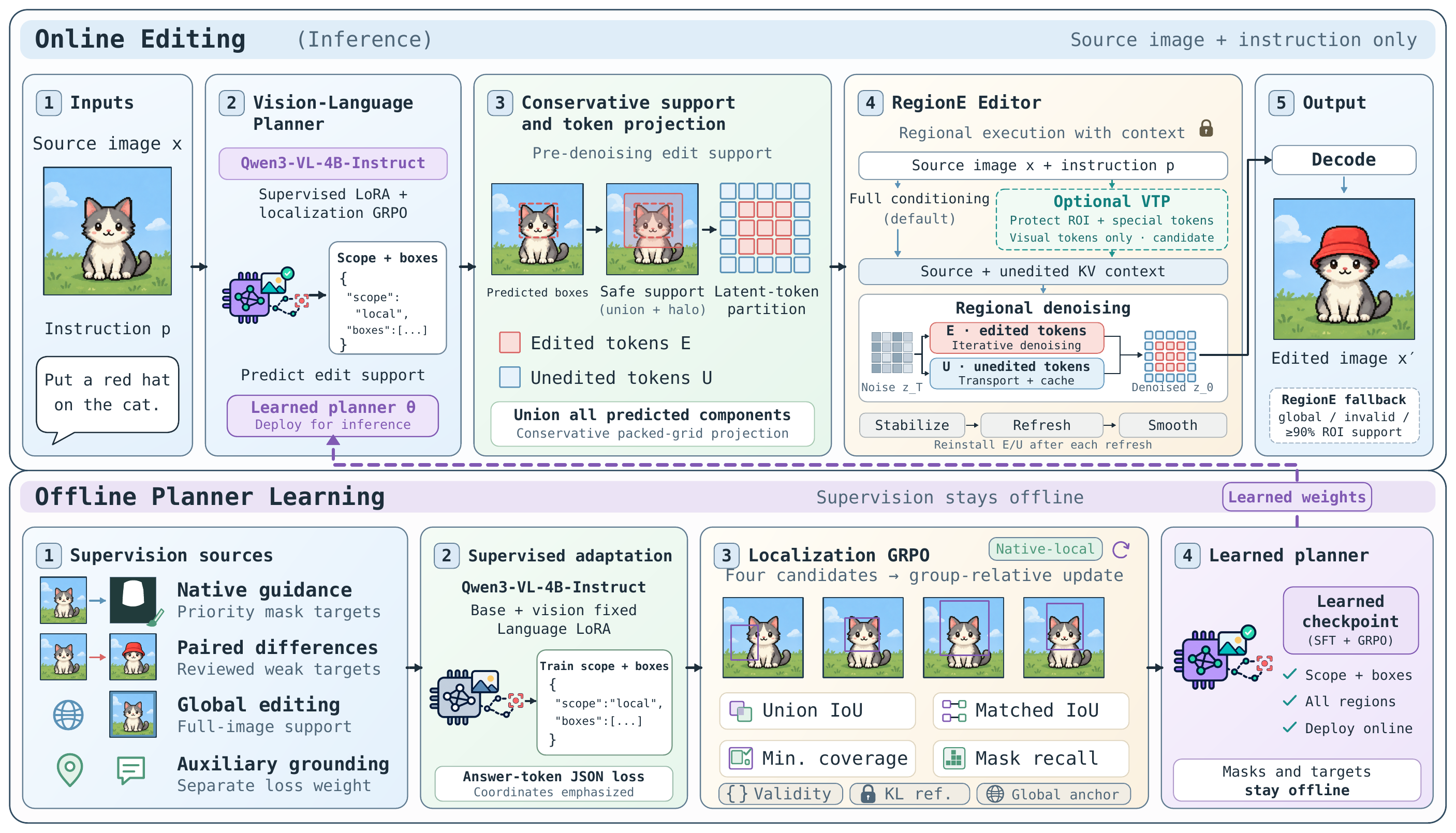}
    \caption{
        \textbf{Overview of \method.}
        \emph{Bottom (offline):} a compact VLM is specialized for
        edit-support localization with supervised LoRA adaptation and a
        localization reward (\cref{sec:planner}).
        \emph{Top (online):} the planner predicts edit support from the
        source image and instruction only. The ROI is conservatively
        expanded and mapped to the diffusion-token grid, where it fixes the
        edited/unedited partition before denoising
        (\cref{sec:roi_regione}), and optionally to the visual-conditioning
        grid, where it protects tokens from pruning (\cref{sec:roi_vtp_main}).
        Global, invalid, or near-full-image plans fall back to native
        RegionE (\cref{sec:fallback}).
    }
    \label{fig:method_overview}
\end{figure*}

\method\ has two parts (\cref{fig:method_overview}): a planner that predicts
edit support before denoising, and a regional executor that turns this
support into a computation schedule for an editor. We build the
executor on RegionE~\cite{chen2025regioneadaptiveregionawaregeneration},
which we review in \cref{sec:prelim}. \cref{sec:full_step_bound} shows
why its speed-up is bounded by region discovery, which motivates the two
components we introduce: the planner (\cref{sec:planner}) and early
regional transport with sparse refreshes (\cref{sec:roi_regione}).
\cref{sec:roi_vtp_main,sec:fallback} describe plan-guided conditioning
pruning, fallback, and runtime accounting.

\subsection{Preliminaries: Region-Aware Editing}
\label{sec:prelim}
\paragraph{Flow-matching editors.}
Instruction-based DiT editors~\cite{step1xedit,qwenimage,fluxkontext}
denoise a latent $z$ of the target image conditioned on the instruction
$p$ and the source image $x$. Following rectified
flow~\cite{liu2023rectifiedflow,lipman2023flowmatching}, $z_t=(1-t)z_0+t\epsilon$
for $t\in[0,1]$, and an $N$-step Euler sampler with
$1=t_1>\dots>t_{N+1}=0$ updates
\begin{equation}
z_{k+1}=z_k-(t_k-t_{k+1})\,v_\theta(z_k,t_k;x,p).
\label{eq:euler}
\end{equation}
The one-step estimate of the clean latent is $\hat z_0^{(k)}=z_k-t_k v_\theta$.
We denote the target-token index set by $\mathcal I$ and call a forward pass
in which all target tokens issue queries a \emph{full-context step}.

\paragraph{RegionE.}
RegionE~\cite{chen2025regioneadaptiveregionawaregeneration} accelerates
such editors without training, in three stages. (i)~\emph{Stabilization}:
the first $K_s$ steps run densely; afterwards, tokens whose estimate
$\hat z_0$ remains similar to the source latent form the unedited set
$\mathcal U$, and the rest form the edited set
$\mathcal E=\mathcal I\setminus\mathcal U$.
(ii)~\emph{Region-aware generation}: between two consecutive full-context
anchor steps $a<b$, unedited tokens are transported in one linear step,
\begin{equation}
z^{\mathcal U}_{b}=z^{\mathcal U}_{a}-(t_a-t_b)\,v^{\mathcal U}_{a},
\label{eq:linear_transport_main}
\end{equation}
while only edited tokens issue queries. They attend to cached keys and
values of the unedited and source tokens (Region-Instruction KV cache), and
their velocity is reused across adjacent steps (adaptive velocity-decay
cache). A forced full-context step refreshes these caches.
(iii)~\emph{Smoothing}: the last $K_m$ steps run densely to remove seams.
With $N=28$, RegionE uses $K_s=6$, one forced refresh at step~16, and
$K_m=2$.

 \subsection{What Bounds Region-Aware Acceleration}
\label{sec:full_step_bound}
Let $C$ be the cost of one full-context step and $T_{\rm fix}$ the cost of
encoders and decoding. A dense editor takes $T_0=T_{\rm fix}+NC$. A schedule
with $K$ full-context steps takes at least $T_{\rm fix}+KC$, even if every
regional step were free, so its speed-up obeys
\begin{equation}
S=\frac{T_0}{T}\le\frac{T_{\rm fix}+NC}{T_{\rm fix}+KC}<\frac{N}{K}.
\label{eq:full_step_bound}
\end{equation}
Under the uniform per-step cost assumption of \cref{eq:full_step_bound}, native
RegionE uses $K=6+1+2=9$ full-context steps, yielding an idealized speedup
ceiling of approximately $28/9=3.11\times$. On our hardware, its measured
end-to-end speedup ranges from $2.15\times$ to $2.44\times$
(\cref{tab:editing_benchmark}). Six of these nine dense steps precede the
edited/unedited partition. Shortening this phase requires a partition that
does not wait for late estimates, which we predict before sampling
(\cref{sec:planner}), and transport of unedited tokens while their early
trajectories remain curved (\cref{sec:roi_regione}).

Our schedule retains two initial dense steps, two full-context refreshes, and
two final smoothing steps, reducing the number of full-context evaluations to
$K=6$. Under the same simplified cost model, this corresponds to an idealized
ceiling of approximately $28/6=4.67\times$, excluding planner overhead. These
estimates characterize the computational opportunity from reducing dense
evaluations rather than strict bounds on measured wall-clock speedup, which
also depends on the actual costs of individual denoising steps, regional
execution, and caching. The complete runtime, including planner latency, is
evaluated using \cref{eq:runtime_decomp}.

\subsection{Pre-Denoising Edit-Support Planner}
\label{sec:planner}
\label{sec:method_overview}
\label{sec:roi_finder}
\label{sec:roi_objective}
\paragraph{Interface.}
Given the source image $x$ and instruction $p$, the planner predicts the
edit scope and a set of source-image boxes:
\begin{equation}
g_\theta(x,p)=(\hat q,\hat{\mathcal B}),\qquad
\hat q\in\{\mathrm{local},\mathrm{global}\}.
\label{eq:planner_interface}
\end{equation}
The boxes describe \emph{computational edit support}: the region whose tokens
must keep iterative updates, which may extend beyond the visible object
(\eg, for additions or pose changes). Their union must cover every requested
component, including spatially separated ones; global scope uses the full
image. The planner sees neither a mask nor an edited target at inference.
The output schema and validity checks are given in
Supplementary Sec.~\ref{app:editor_protocol}.

\paragraph{Supervision.}
\label{sec:roi_training_data}
We train on 253,041 examples (Supplementary Tab.~\ref{tab:roi_datasets}).
Native edit guidance comes from GIER, HumanEdit, and first-turn
MagicBrush~\cite{Shi_2020_ACCV,bai2024humanedit,NEURIPS2023_64008fa3}, while
quality-filtered image-pair differences from IER and RealEdit provide weaker
change-support
targets~\cite{tan2019expressingvisualrelationshipslanguage,Sushko_2025_CVPR}.
Global edits, including MA5k-Req~\cite{Shi_2021_CVPR}, use full-image support.
gRefCOCO and ReasonSeg~\cite{Liu_2023_CVPR,Lai_2024_CVPR} provide auxiliary
grounding. We reserve EditBench~\cite{Wang_2023_CVPR} and
Inter-Edit-Test~\cite{Liu_2026_CVPR} for diagnostic pools. Loss weights allocate
70\% to local editing, 15\% to global scope, and 15\% to grounding.
Image-family grouping reduces split leakage (Supplementary
Sec.~\ref{app:preprocessing}).

\paragraph{Training.}
We denote the SFT+GRPO planner by \QData. It adapts
Qwen3-VL-4B-Instruct~\cite{bai2025qwen3vltechnicalreport} via language-module
LoRA~\cite{hu2021loralowrankadaptationlarge}. Answer-token
cross-entropy with doubled coordinate-token weight trains direct scope/box
prediction without a reasoning trace. We then refine localization with
GRPO~\cite{shao2024deepseekmathpushinglimitsmathematical}, sampling four
answers per instruction and scoring each with
\begin{equation}
r(y)=
\begin{cases}
0, & \text{invalid or truncated},\\
0.02, & \text{valid but wrong scope},\\
r_{\rm loc}, & \text{otherwise},
\end{cases}
\label{eq:roi_reward}
\end{equation}
where $r_{\rm loc}=0.50J_{\cup}+0.20J_{\rm match}+0.20C_{\min}+0.05R_M+0.05$
combines union IoU $J_\cup$, Hungarian-matched box IoU $J_{\rm match}$,
minimum coverage over target boxes $C_{\min}$, and native-mask recall $R_M$.
The coverage terms are particularly important for regional acceleration:
false-negative support predictions may prevent requested components from
receiving sufficient iterative denoising, potentially resulting in incomplete
edits. In contrast, false-positive predictions primarily increase computation
by enlarging the region processed at every step, eventually eliminating the
acceleration benefit or triggering fallback. Our reward therefore combines
spatial overlap with component-level coverage and native-mask recall, favoring
conservative localization while retaining a penalty for unnecessarily large
regions. Unlike RePlan~\cite{qu2026replanreasoningguidedregionplanning}, which
rewards image-level editing outcomes, our reward directly optimizes the
geometry of the predicted edit support. Full objectives and hyperparameters are
in Supplementary Sec.~\ref{app:training_details}.

\subsection{Plan-Guided Regional Execution}
\label{sec:roi_regione}
\label{sec:conservative_roi}
\label{sec:roi_projection}
\paragraph{Token partition.}
We map the boxes through the editor's resize and latent-packing transforms,
rasterize their union on the diffusion-token grid, and add an $h$-token
context boundary:
\begin{equation}
\begin{split}
M^{\rm safe}&=
\operatorname{Dilate}
\bigl(\operatorname{Rasterize}(\hat{\mathcal B}),h\bigr),\\
\mathcal E&=\{i:M^{\rm safe}(i)=1\},\qquad
\mathcal U=\mathcal I\setminus\mathcal E.
\end{split}
\label{eq:dit_partition}
\end{equation}
Any token whose footprint touches a box is included, and we use $h=2$.
 This partition replaces RegionE's diffusion-derived one. It is reinstalled
after every full-context refresh, so that refreshes do not silently restore
native region discovery.

\paragraph{Early transport with sparse refreshes.}
With the partition known at step~0, regional execution could start as soon
as one velocity estimate exists. The obstacle is accuracy, not
localization: \cref{eq:linear_transport_main} assumes a straight trajectory,
and early trajectories are curved. Over a segment of length
$\Delta=t_a-t_b$, linear transport deviates from the true path by
\begin{equation}
\bigl\|z^{(i)}_b-\hat z^{(i)}_b\bigr\|
=\Bigl\|\int_{t_b}^{t_a}\!\bigl(v^{(i)}(s)-v^{(i)}_a\bigr)\,ds\Bigr\|
\le\tfrac{\kappa}{2}\,\Delta^2,
\label{eq:transport_error}
\end{equation}
Here, $\kappa$ bounds the temporal variation of the token velocity along the
segment. \Cref{eq:transport_error} therefore bounds the local error of linear
transport initialized from the same state, rather than the accumulated error
over the full sampling trajectory. For two equal-length subsegments with the
same curvature bound, inserting a full-context refresh halves the sum of their
local error bounds. Although trajectory and caching errors may propagate across
segments, periodic refreshes re-estimate the unedited-token velocity and update
the cached context, limiting the drift caused by prolonged linear transport.

\begin{figure*}[!tp]
  \centering
  \includegraphics[
    width=\textwidth,
    height=.69\textheight,
    keepaspectratio
  ]{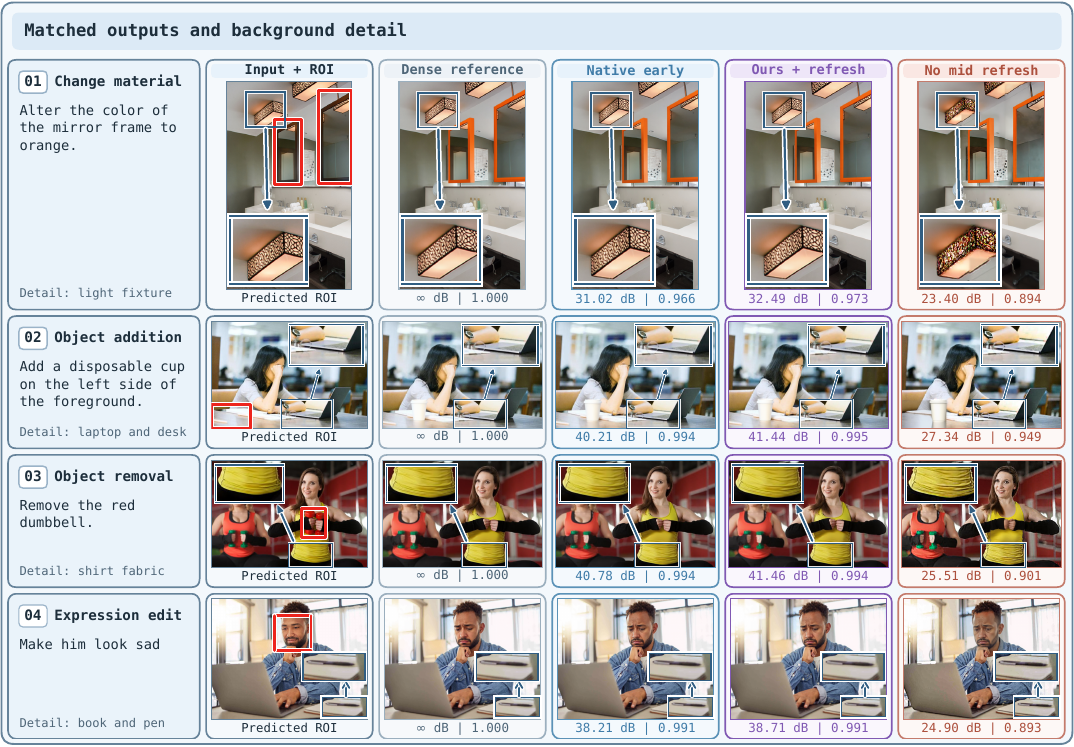}
\caption{\textbf{Matched outputs for early regional transport with sparse
  full-context refreshes.} \emph{Native early} applies our schedule to
  RegionE's own diffusion-derived partition; \emph{No mid refresh} removes
  the refreshes at steps~6 and~18. Values below the outputs
  are PSNR (dB) and SSIM relative to the same-seed dense reference.}
  \label{fig:roi_matched_outputs}
\end{figure*}

Motivated by the higher curvature of early denoising trajectories, we begin
regional execution after $K_s=2$ dense steps, introduce full-context refreshes
at steps~6 and~18, and retain RegionE's two final smoothing steps. This
schedule shortens the early transport interval while requiring only six
full-context evaluations. Edited tokens retain RegionE's iterative updates and
caching mechanisms. We evaluate the resulting latency--fidelity trade-off in
\cref{sec:ablations} (\cref{fig:roi_matched_outputs,fig:roi_refresh_ablation}).

\subsection{Plan-Guided Conditioning Pruning}
\label{sec:roi_vtp_main}
In Qwen-Image-Edit and Step1X-Edit, a VLM encoder supplies visual prompt
tokens to the DiT. For Qwen-Image-Edit, image-pad positions in the
tokenized prompt identify the visual rows in the prompt embeddings.
We project the safe edit support onto the visual-token grid and retain
all intersecting tokens $\mathcal P$ and mandatory special tokens
$\mathcal S$. OC-VTP~\cite{li2026objectcentricvisiontokenpruning} selects
context tokens to fill the remaining budget $B'$.
\begin{equation}
\begin{split}
\mathcal K&=\mathcal P\cup\mathcal S\cup
\operatorname{Select}_{\rm OC\text{-}VTP}\bigl(\mathcal V\setminus(\mathcal P\cup\mathcal S),\,B'\bigr),\\
B'&=\max(0,\,B-|\mathcal P\cup\mathcal S|).
\end{split}
\label{eq:protected_vtp_main}
\end{equation}
OC-VTP was designed for VLM question answering; our change is that the edit
region is protected rather than ranked. When protected tokens exceed $B$, or
on fallback, full conditioning is used. FLUX.1 Kontext has no such visual
prompt sequence and is excluded (Supplementary Sec.~\ref{sec:roi_ocvtp}).

\subsection{Fallback and Runtime Accounting}
\label{sec:fallback}
\label{sec:runtime_complexity}
The planner does not provide calibrated confidence estimates, so routing
follows deterministic rules. Invalid predictions, global-scope predictions, and
local predictions whose undilated support covers at least 90\% of the image are
executed with native RegionE, including its original region discovery,
schedule, and caching policy. These fallback cases preserve RegionE's execution
behavior while incurring additional planner latency. In contrast, a valid local
plan that omits required edit support may not trigger fallback, potentially
resulting in incomplete edits. The coverage-aware reward in
\cref{eq:roi_reward} and the conservative $h$-token expansion in
\cref{eq:dit_partition} mitigate this risk but do not guarantee complete
support. We therefore report fallback frequency alongside output fidelity and
latency, charging planner time to every request:
\begin{equation}
T_{\rm total}=T_{\rm ROI}+T_{\rm edit},
\label{eq:runtime_decomp}
\end{equation}
where $T_{\rm ROI}$ covers planner input processing, generation, and parsing,
and $T_{\rm edit}$ the complete editing process.

\section{Experiments}
\label{sec:experiments}
\label{sec:benchmarks}
\label{sec:results}

We first evaluate end-to-end editing (\cref{sec:iie_benchmark}), then the
planner on its own (\cref{sec:planner_benchmark}), and finally the design
choices of regional execution (\cref{sec:ablations}).

\subsection{Setup}
\label{sec:setup}
\paragraph{Editors and benchmarks.}
We evaluate Step1X-Edit-v1p1 and Qwen-Image-Edit (original release) on
GEdit-Bench English (606 pairs, 11 tasks), and FLUX.1 Kontext-dev on
KontextBench (1,026 pairs, five tasks)~\cite{step1xedit,qwenimage,fluxkontext}.
All use 28 sampling steps with respective guidance scales of 6.0, 4.0, and 2.5.
Comparisons share checkpoints, input transforms, reference conditioning,
seed 110, and BF16 precision. Experiments use three NVIDIA RTX 4090 GPUs.

\paragraph{Compared methods.}
We compare vanilla editing, TeaCache, RAS, native RegionE with released
settings, and \method, \ie, the \QData\ planner with plan-guided regional
execution (\cref{sec:roi_regione}). For Step1X-Edit and Qwen-Image-Edit, we
additionally evaluate \method\ $+$ VTP (\cref{sec:roi_vtp_main}).

\paragraph{Metrics.}
We evaluate fidelity to same-seed vanilla outputs using PSNR,
SSIM~\cite{wang2004ssim}, and LPIPS-Alex~\cite{zhang2018lpips}. We use Gemini~4
Hydrogen (\texttt{gemini-4-hydrogen}) at the medium thinking level to evaluate
contextual editing quality with the G-SC, G-PQ, and G-O
protocol~\cite{chen2025regioneadaptiveregionawaregeneration}. We macro-average
these scores across tasks. We measure latency with batch size one and GPU
synchronization (\cref{eq:runtime_decomp}). On held-out planner data
(Supplementary Sec.~\ref{app:loc_protocol}), we measure source-macro union IoU and output
validity on 1,100 native-local examples, global-scope accuracy on 300 examples,
and p95 planner latency.

\begin{table*}[!t]
\centering
\caption{Full image-editing benchmarks on a 3$\times$ NVIDIA RTX 4090 node (24\,GB each, BF16, pipeline-sharded over PCIe). \method\ uses full
conditioning; $+$\,VTP adds plan-guided conditioning pruning. PSNR, SSIM, and LPIPS compare outputs with their paired
vanilla outputs; the vanilla entries are self-comparisons.
Latencies are full-benchmark means in seconds, including fallback cases.
$T_{\rm edit}$ spans condition encoding through VAE decoding, and
$T_{\rm ROI}$ counts the planner. Speedup divides mean vanilla latency by
mean $T_{\rm total}$ on the same requests.}
\label{tab:editing_benchmark}
\begingroup
\footnotesize
\setlength{\tabcolsep}{3pt}
\renewcommand{\arraystretch}{1.08}
\begin{tabularx}{\textwidth}{@{}l*{10}{>{\centering\arraybackslash}X}@{}}
\toprule
Method & PSNR$\uparrow$ & SSIM$\uparrow$ & LPIPS$\downarrow$
& G-SC$\uparrow$ & G-PQ$\uparrow$ & G-O$\uparrow$
& $T_{\rm ROI}\downarrow$ & $T_{\rm edit}\downarrow$
& $T_{\rm total}\downarrow$ & Speedup$\uparrow$ \\
\midrule

\multicolumn{11}{@{}l}{\textbf{GEdit-Bench English (606); Step1X-Edit-v1p1~\cite{step1xedit}}}\\
\addlinespace[2pt]
Vanilla~\cite{step1xedit} & $\infty$ & 1.0000 & 0.0000 & 6.49 & 6.65 & 6.13 & 0.00 & 66.66 & 66.66 & 1.00 \\
TeaCache~\cite{liu2025teacache} & 28.54 & 0.9318 & 0.0712 & 6.39 & 6.55 & 6.03 & 0.00 & 28.76 & 28.76 & 2.32 \\
RAS~\cite{liu2026ras} & 27.08 & 0.8986 & 0.0989 & 6.28 & 6.36 & 5.88 & 0.00 & 39.16 & 39.16 & 1.70 \\
RegionE~\cite{chen2025regioneadaptiveregionawaregeneration} & 30.96 & 0.9487 & 0.0525 & 6.47 & 6.59 & 6.09 & 0.00 & 27.51 & 27.51 & 2.42 \\
\method\ (ours) & 29.89 & 0.9464 & 0.0610 & 6.46 & 6.58 & 6.07 & 1.04 & 20.10 & 21.14 & 3.15 \\
\method\ $+$ VTP & 29.61 & 0.9472 & 0.0628 & 6.44 & 6.59 & 6.06 & 1.04 & 19.34 & 20.38 & 3.27 \\
\midrule

\multicolumn{11}{@{}l}{\textbf{GEdit-Bench English (606); Qwen-Image-Edit~\cite{qwenimage}}}\\
\addlinespace[2pt]
Vanilla~\cite{qwenimage} & $\infty$ & 1.0000 & 0.0000 & 6.65 & 6.82 & 6.30 & 0.00 & 109.06 & 109.06 & 1.00 \\
TeaCache~\cite{liu2025teacache} & 30.62 & 0.9214 & 0.0478 & 6.55 & 6.66 & 6.16 & 0.00 & 53.46 & 53.46 & 2.04 \\
RAS~\cite{liu2026ras} & 29.41 & 0.8995 & 0.0574 & 6.54 & 6.60 & 6.13 & 0.00 & 73.69 & 73.69 & 1.48 \\
RegionE~\cite{chen2025regioneadaptiveregionawaregeneration} & 33.79 & 0.9619 & 0.0286 & 6.65 & 6.76 & 6.27 & 0.00 & 50.73 & 50.73 & 2.15 \\
\method\ (ours) & 32.34 & 0.9477 & 0.0390 & 6.61 & 6.78 & 6.26 & 1.04 & 35.80 & 36.84 & 2.96 \\
\method\ $+$ VTP & 31.98 & 0.9485 & 0.0386 & 6.62 & 6.75 & 6.25 & 1.04 & 35.08 & 36.12 & 3.02 \\
\midrule

\multicolumn{11}{@{}l}{\textbf{KontextBench (1,026); FLUX.1 Kontext-dev~\cite{fluxkontext}}}\\
\addlinespace[2pt]
Vanilla~\cite{fluxkontext} & $\infty$ & 1.0000 & 0.0000 & 6.10 & 6.83 & 5.93 & 0.00 & 32.84 & 32.84 & 1.00 \\
TeaCache~\cite{liu2025teacache} & 27.24 & 0.8588 & 0.1182 & 5.94 & 6.55 & 5.74 & 0.00 & 13.86 & 13.86 & 2.37 \\
RAS~\cite{liu2026ras} & 25.26 & 0.8194 & 0.1608 & 5.91 & 6.51 & 5.70 & 0.00 & 18.35 & 18.35 & 1.79 \\
RegionE~\cite{chen2025regioneadaptiveregionawaregeneration} & 30.79 & 0.9043 & 0.0705 & 5.98 & 6.65 & 5.77 & 0.00 & 13.45 & 13.45 & 2.44 \\
\method\ (ours) & 29.44 & 0.9049 & 0.0793 & 6.08 & 6.79 & 5.89 & 1.08 & 11.32 & 12.40 & 2.65 \\
\bottomrule
\end{tabularx}
\endgroup
\end{table*}
\subsection{Image Editing Benchmark}
\label{sec:iie_benchmark}
Including planner time and fallback cases, \method\ reduces mean latency to
21.14, 36.84, and 12.40~s on Step1X-Edit, Qwen-Image-Edit, and FLUX.1 Kontext,
respectively
(\cref{tab:editing_benchmark}). These are $3.15\times$, $2.96\times$, and
$2.65\times$ speedups over vanilla and $1.30\times$, $1.38\times$, and
$1.08\times$ over native RegionE. \method\ is faster than TeaCache and RAS
on each editor and scores better on all six fidelity and contextual metrics.

Fidelity means include fallbacks. With full conditioning, \method\ lowers
PSNR by 1.07--1.45~dB and increases LPIPS relative to native RegionE. SSIM decreases by up to 0.0142 on the
two GEdit-Bench editors and increases by 0.0006 on FLUX.1 Kontext. G-O is
0.02 points lower on Step1X-Edit and 0.01 lower on Qwen-Image-Edit. On
FLUX.1 Kontext, G-SC, G-PQ, and G-O rise by 0.10, 0.14, and 0.12 points,
respectively. G-O is within 0.06 points of vanilla on all three editors.

\begin{table}[t]
\centering
\caption{Fallback decisions on the full ROI caches. Large denotes a
local ROI covering at least 90\% of the image before dilation.}
\label{tab:fallback_routing}
\footnotesize
\setlength{\tabcolsep}{3pt}
\begin{tabular}{@{}lrrrr@{}}
\toprule
Dataset & Global & Large & Invalid & Fallback \\
\midrule
GEdit-Bench & 78 & 113 & 0 & 191/606 \\
KontextBench & 83 & 454 & 0 & 537/1,026 \\
\bottomrule
\end{tabular}
\end{table}

\paragraph{Fallback.}
Step1X-Edit and Qwen-Image-Edit share the GEdit-Bench predictions.
Large ROIs account for 454 of 537 KontextBench fallbacks
(\cref{tab:fallback_routing}). Fallback cases use native RegionE and incur
planner time, which helps explain the $1.08\times$ gain over RegionE on
FLUX.1 Kontext.

\subsection{Planner Localization}
\label{sec:planner_benchmark}

\begin{table}[t]
\centering
\caption{Held-out planner evaluation. IoU and validity use the native-local
pool. Scope accuracy uses the global pool. Latency is planner p95.}
\label{tab:planner_results}
\begingroup
\footnotesize
\setlength{\tabcolsep}{3pt}
\renewcommand{\arraystretch}{1.08}
\begin{tabularx}{\columnwidth}{@{}l*{4}{>{\centering\arraybackslash}X}@{}}
\toprule
Planner & IoU$\uparrow$ & Valid$\uparrow$ & Scope$\uparrow$ & p95 (s)$\downarrow$\\
\midrule
RePlan (native interface) & 0.536 & 0.959 & 0.687 & 6.04 \\
Qwen3-VL-4B, untuned & 0.485 & 0.942 & 0.513 & 1.48 \\
Qwen3-VL-4B + SFT & 0.688 & 0.996 & 0.837 & 1.26 \\
\QData: SFT + GRPO & \textbf{0.732} & \textbf{0.999} & \textbf{0.920} & \textbf{1.18} \\
\bottomrule
\end{tabularx}
\endgroup
\end{table}

The native-local test examples come from held-out splits of the editing
datasets used to train \QData. RePlan uses its native prompt and output interface.
In \cref{tab:planner_results}, \QData\ reaches 0.732 union IoU, 0.196 above
RePlan, and 99.9\% validity. Their p95 latencies are 1.18 and 6.04~s,
respectively, a $5.12\times$ ratio. Within the Qwen backbone, SFT raises IoU
from 0.485 to 0.688. GRPO then raises it to 0.732 and improves global-scope
accuracy from 83.7\% to 92.0\%.

\subsection{Analysis of Regional Execution}
\label{sec:ablations}

\begin{figure}[t]
  \centering
  \includegraphics[width=\linewidth]{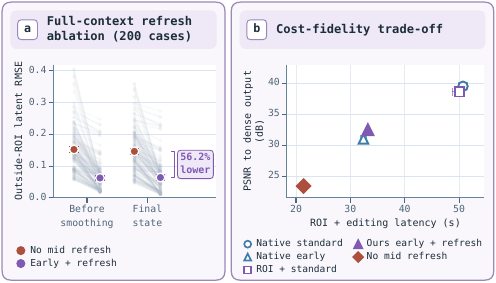}
\caption{\textbf{Early regional transport with sparse full-context
  refreshes.}
  (a) Outside-ROI latent RMSE relative to same-seed dense execution on
  200 local GEdit-Bench cases, before smoothing and at the final state.
  Gray lines connect paired measurements.
  (b) Latency versus PSNR to the dense output for the mirror case in
  \cref{fig:roi_matched_outputs} (case~01). \emph{Native} uses RegionE's partition.
  \emph{ROI} and \emph{Ours}
  use the planner partition. \emph{Standard} and \emph{early} denote the
  released and proposed schedules. \emph{No mid refresh} omits both refreshes
  from the early schedule. Latencies average three editing runs and include
  mean planner time for planner variants.}
  \label{fig:roi_refresh_ablation}
\end{figure}

\paragraph{Early transport and sparse refreshes.}
On 200 task-balanced local GEdit-Bench pairs with Qwen-Image-Edit, we compare
schedules with and without full-context refreshes at steps~6 and~18, keeping
the predicted partition and remaining sampling schedule fixed. Mean final
outside-ROI latent RMSE drops from 0.1466 to 0.0643, a 56.2\% reduction
computed from the unrounded means (95\% CI: 52.1--60.3\%,
\cref{fig:roi_refresh_ablation}a). PSNR to the same-seed dense output increases by
7.43~dB (95\% CI: 6.76--8.12~dB), and image-query work rises from 18.76\%
to 25.50\% of dense execution. \Cref{fig:roi_matched_outputs} shows selected
examples of the refresh comparison.

\paragraph{Partition source.}
We compare the planner partition with a diffusion-derived RegionE partition
under the same early schedule. The planner partition uses 25.50\% of dense
image-query work versus 28.96\% for \emph{Native early}, with a paired PSNR
gain of 0.50~dB (95\% CI: $[0.14, 0.88]$). \emph{Native early} is faster on
the mirror example in \cref{fig:roi_refresh_ablation}b. Predicted support is
available before sampling and can guide conditioning pruning from step~1
(\cref{sec:roi_vtp_main}). \Cref{tab:editing_benchmark} compares the combined
planner and early schedule with native RegionE using its released schedule.

\paragraph{Conditioning pruning.}
Adding VTP reduces mean total latency to 20.38~s on Step1X-Edit (3.6\% lower)
and 36.12~s on Qwen-Image-Edit (2.0\% lower), for $3.27\times$ and
$3.02\times$ speedups over vanilla (\cref{tab:editing_benchmark}). Relative
to \method\ without VTP, PSNR drops by 0.28--0.36~dB, and the contextual scores change by
at most 0.03 points.

\section{Conclusion}
\label{sec:conclusion}
Region-aware editing accelerators such as RegionE use their initial dense
denoising steps to stabilize the trajectory and identify the edit region.
These dense evaluations limit the speedup. \method\ predicts edit support
before denoising with a compact planner that takes 1.04--1.08~s on average
across the benchmarks. For eligible local edits, the frozen editor uses
this support with an early schedule that starts regional execution after
two dense steps. Sparse full-context refreshes shorten the intervals of
linear transport and limit drift where the early trajectories bend. Under
the same early schedule, the planner partition reduces image-query work
and improves PSNR.

With full conditioning, the combined system achieves
$2.65$--$3.15\times$ end-to-end speedups over the corresponding vanilla
editors. Visual-conditioning pruning yields $3.02$--$3.27\times$
speedups on Qwen-Image-Edit and Step1X-Edit. These full-benchmark results
include planner time and fallback cases. More broadly, the results
suggest treating edit localization as a reusable input to the editor's
computation, one that can also govern token pruning, cache policies,
and refresh schedules, or be supplied directly by a user's box or mask.

\paragraph{Limitations.}
Our gains depend on how often edits are local and compact. On KontextBench,
52\% of requests fall back to native RegionE, mostly because their predicted
support covers almost the whole image, which limits the gain over RegionE
to $1.08\times$. With full conditioning, PSNR to the dense output is
1.07--1.45~dB lower than native RegionE's across the full benchmarks,
including fallbacks. A valid but incomplete plan can pass the fallback
checks and omit part of the requested edit. The planner predicts boxes
and lacks calibrated confidence. The editing benchmarks use one seed and
one pipeline-sharded GPU node. Absolute latencies and small score
differences may vary across setups.

\paragraph{Future work.}
Beyond regional computation and token pruning, we will use the predicted ROI
as an explicit spatial condition for the editor itself, to steer edits toward
the intended region when the vanilla editor changes the wrong one. We will
compare the vanilla editor, \method, and \method\ with ROI conditioning on
the same inputs and seeds, and measure edit localization and background
preservation alongside instruction following and end-to-end latency.

\section*{Acknowledgements}
This work has been partially supported by the Spanish project PID2025-170489NB-I00 funded by MICIU/AEI/10.13039/501100011033 and by ICREA under the ICREA Academia programme.

{
    \small
    \bibliographystyle{ieeenat_fullname}
    \bibliography{main}

@String(CVPR= {IEEE Conf. Comput. Vis. Pattern Recog.})

@String(ICCV= {Int. Conf. Comput. Vis.})

@String(ECCV= {Eur. Conf. Comput. Vis.})

@String(ACCV  = {ACCV})

@String(ICLR = {Int. Conf. Learn. Represent.})

@String(AAAI = {AAAI})

@String(CVPR  = {CVPR})

@String(ICCV  = {ICCV})

@String(ECCV  = {ECCV})

@String(ICLR  = {ICLR})

@article{qwenimage,
      title={{Qwen-Image} Technical Report}, 
      author={Chenfei Wu and Jiahao Li and Jingren Zhou and Junyang Lin and Kaiyuan Gao and Kun Yan and Sheng-ming Yin and Shuai Bai and Xiao Xu and Yilei Chen and Yuxiang Chen and Zecheng Tang and Zekai Zhang and Zhengyi Wang and An Yang and Bowen Yu and Chen Cheng and Dayiheng Liu and Deqing Li and Hang Zhang and Hao Meng and Hu Wei and Jingyuan Ni and Kai Chen and Kuan Cao and Liang Peng and Lin Qu and Minggang Wu and Peng Wang and Shuting Yu and Tingkun Wen and Wensen Feng and Xiaoxiao Xu and Yi Wang and Yichang Zhang and Yongqiang Zhu and Yujia Wu and Yuxuan Cai and Zenan Liu},
      year={2025},
      eprint={2508.02324},
      
      url={https://arxiv.org/abs/2508.02324},
      journal={arXiv preprint arXiv:2508.02324}
}

@article{fluxkontext,
  title={{FLUX.1 Kontext}: Flow Matching for In-Context Image Generation and Editing in Latent Space},
  author={Black Forest Labs and Stephen Batifol and A. Blattmann and Frederic Boesel and Saksham Consul and Cyril Diagne and Tim Dockhorn and Jack English and Zion English and Patrick Esser and Sumith Kulal and Kyle Lacey and Yam Levi and Cheng Li and Dominik Lorenz and Jonas Muller and Dustin Podell and Robin Rombach and Harry Saini and Axel Sauer and Luke Smith},
  journal={arXiv preprint arXiv:2506.15742},
  year={2025},
  url={https://api.semanticscholar.org/CorpusID:279464475}
}

@inproceedings{peebles2023dit,
      title={Scalable Diffusion Models with Transformers}, 
      author={William Peebles and Saining Xie},
      year={2023},
      
      
      url={https://arxiv.org/abs/2212.09748},
      booktitle={Proceedings of the IEEE/CVF International Conference on Computer Vision (ICCV)}
}

@article{step1xedit,
      title={{Step1X-Edit}: A Practical Framework for General Image Editing}, 
      author={Shiyu Liu and Yucheng Han and Peng Xing and Fukun Yin and Rui Wang and Wei Cheng and Jiaqi Liao and Yingming Wang and Honghao Fu and Chunrui Han and Guopeng Li and Yuang Peng and Quan Sun and Jingwei Wu and Yan Cai and Zheng Ge and Ranchen Ming and Lei Xia and Xianfang Zeng and Yibo Zhu and Binxing Jiao and Xiangyu Zhang and Gang Yu and Daxin Jiang},
      year={2025},
      eprint={2504.17761},
      
      url={https://arxiv.org/abs/2504.17761},
      journal={arXiv preprint arXiv:2504.17761}
}

@article{chen2025regioneadaptiveregionawaregeneration,
  title   = {RegionE: Adaptive Region-Aware Generation for Efficient Image Editing},
  author  = {Pengtao Chen and Xianfang Zeng and Maosen Zhao and Mingzhu Shen and Peng Ye and Bangyin Xiang and Zhibo Wang and Wei Cheng and Gang Yu and Tao Chen},
  journal = {arXiv preprint arXiv:2510.25590},
  year    = {2025}
}

@misc{qin2025spoteditselectiveregionediting,
      title={SpotEdit: Selective Region Editing in Diffusion Transformers}, 
      author={Zhibin Qin and Zhenxiong Tan and Zeqing Wang and Songhua Liu and Xinchao Wang},
      year={2025},
      eprint={2512.22323},
      archivePrefix={arXiv},
      primaryClass={cs.CV},
      url={https://arxiv.org/abs/2512.22323}, 
}

@article{qu2026replanreasoningguidedregionplanning,
      title={{RePlan}: Reasoning-guided Region Planning for Complex Instruction-based Image Editing}, 
      author={Tianyuan Qu and Lei Ke and Xiaohang Zhan and Longxiang Tang and Yuqi Liu and Bohao Peng and Bei Yu and Dong Yu and Jiaya Jia},
      year={2026},
      eprint={2512.16864},
      
      url={https://arxiv.org/abs/2512.16864},
      journal={arXiv preprint arXiv:2512.16864}
}

@article{li2026objectcentricvisiontokenpruning,
      title={Object-Centric Vision Token Pruning for Vision Language Models}, 
      author={Guangyuan Li and Rongzhen Zhao and Jinhong Deng and Yanbo Wang and Joni Pajarinen},
      year={2026},
      eprint={2511.20439},
      
      url={https://arxiv.org/abs/2511.20439},
      journal={arXiv preprint arXiv:2511.20439}
}

@inproceedings{nitzan2024lazydiffusiontransformerinteractive,
      title={Lazy Diffusion Transformer for Interactive Image Editing}, 
      author={Yotam Nitzan and Zongze Wu and Richard Zhang and Eli Shechtman and Daniel Cohen-Or and Taesung Park and Michaël Gharbi},
      year={2024},
      
      
      url={https://arxiv.org/abs/2404.12382},
      booktitle={European Conference on Computer Vision (ECCV)}
}

@misc{diffedit,
      title={DiffEdit: Diffusion-based semantic image editing with mask guidance}, 
      author={Guillaume Couairon and Jakob Verbeek and Holger Schwenk and Matthieu Cord},
      year={2022},
      eprint={2210.11427},
      archivePrefix={arXiv},
      primaryClass={cs.CV},
      url={https://arxiv.org/abs/2210.11427}, 
}

@article{hieredit,
      title={{HierEdit}: Region-Aware Hierarchical Diffusion for Efficient High-Resolution Editing}, 
      author={Yuyao Zhang and Alexander Huang-Menders and Yu-Wing Tai},
      year={2026},
      eprint={2605.17294},
      
      url={https://arxiv.org/abs/2605.17294},
      journal={arXiv preprint arXiv:2605.17294}
}

@article{cai2026editmeanregionawareadapter,
      title={{Edit Where You Mean}: Region-Aware Adapter Injection for Mask-Free Local Image Editing}, 
      author={Honghao Cai and Xiangyuan Wang and Yunhao Bai and Haohua Chen and Tianze Zhou and Runqi Wang and Wei Zhu and Yibo Chen and Xu Tang and Yao Hu and Zhen Li},
      year={2026},
      eprint={2604.23763},
      
      url={https://arxiv.org/abs/2604.23763},
      journal={arXiv preprint arXiv:2604.23763}
}

@inproceedings{eedit,
      title={{EEdit}: Rethinking the Spatial and Temporal Redundancy for Efficient Image Editing}, 
      author={Zexuan Yan and Yue Ma and Chang Zou and Wenteng Chen and Qifeng Chen and Linfeng Zhang},
      year={2025},
      
      
      url={https://arxiv.org/abs/2503.10270},
      booktitle={Proceedings of the IEEE/CVF International Conference on Computer Vision (ICCV)}
}

@inproceedings{sito,
  title={Training-free and hardware-friendly acceleration for diffusion models via similarity-based token pruning},
  author={Zhang, Evelyn and Tang, Jiayi and Ning, Xuefei and Zhang, Linfeng},
  booktitle={Proceedings of the AAAI Conference on Artificial Intelligence},
  volume={39},
  number={9},
  pages={9878--9886},
  year={2025}
}

@inproceedings{visionzip,
      title={{VisionZip}: Longer is Better but Not Necessary in Vision Language Models}, 
      author={Senqiao Yang and Yukang Chen and Zhuotao Tian and Chengyao Wang and Jingyao Li and Bei Yu and Jiaya Jia},
      year={2025},
      
      
      url={https://arxiv.org/abs/2412.04467},
      booktitle={Proceedings of the IEEE/CVF Conference on Computer Vision and Pattern Recognition (CVPR)}
}

@inproceedings{atpllava,
      title={{ATP-LLaVA}: Adaptive Token Pruning for Large Vision Language Models}, 
      author={Xubing Ye and Yukang Gan and Yixiao Ge and Xiao-Ping Zhang and Yansong Tang},
      year={2025},
      
      
      url={https://arxiv.org/abs/2412.00447},
      booktitle={Proceedings of the IEEE/CVF Conference on Computer Vision and Pattern Recognition (CVPR)}
}

@article{hawk,
      title={{HAWK}: Head Importance-Aware Visual Token Pruning in Multimodal Models}, 
      author={Qihui Zhu and Tao Zhang and Yuchen Wang and Zijian Wen and Mengjie Zhang and Shuangwu Chen and Xiaobin Tan and Jian Yang and Yang Liu and Zhenhua Dong and Xianzhi Yu and Yinfei Pan},
      year={2026},
      eprint={2604.07812},
      
      url={https://arxiv.org/abs/2604.07812},
      journal={arXiv preprint arXiv:2604.07812}
}

@inproceedings{CROP,
      title={{CROP}: Contextual Region-Oriented Visual Token Pruning}, 
      author={Jiawei Guo and Feifei Zhai and Pu Jian and Qianrun Wei and Yu Zhou},
      year={2025},
      
      
      url={https://arxiv.org/abs/2505.21233},
      booktitle={Proceedings of the Conference on Empirical Methods in Natural Language Processing (EMNLP)}
}

@inproceedings{NEURIPS2023_64008fa3,
 author = {Zhang, Kai and Mo, Lingbo and Chen, Wenhu and Sun, Huan and Su, Yu},
 booktitle = {Advances in Neural Information Processing Systems},
 doi = {10.52202/075280-1365},
 editor = {A. Oh and T. Naumann and A. Globerson and K. Saenko and M. Hardt and S. Levine},
 pages = {31428--31449},
 publisher = {Curran Associates, Inc.},
 title={{MagicBrush}: A Manually Annotated Dataset for Instruction-Guided Image Editing},
 url = {https://proceedings.neurips.cc/paper_files/paper/2023/file/64008fa30cba9b4d1ab1bd3bd3d57d61-Paper-Datasets_and_Benchmarks.pdf},
 volume = {36},
 year = {2023}
}

@article{bai2024humanedit,
  title={{HumanEdit}: A High-Quality Human-Rewarded Dataset for Instruction-based Image Editing},
  author={Bai, Jinbin and Chow, Wei and Yang, Ling and Li, Xiangtai and Li, Juncheng and Zhang, Hanwang and Yan, Shuicheng},
  journal={arXiv preprint arXiv:2412.04280},
  year={2024}
}

@InProceedings{Shi_2020_ACCV,
author="Shi, Jing
and Xu, Ning
and Bui, Trung
and Dernoncourt, Franck
and Wen, Zheng
and Xu, Chenliang",
editor="Ishikawa, Hiroshi
and Liu, Cheng-Lin
and Pajdla, Tomas
and Shi, Jianbo",
title="A Benchmark and Baseline for Language-Driven Image Editing",
booktitle="Computer Vision -- ACCV 2020",
year="2021",
publisher="Springer International Publishing",
address="Cham",
pages="636--651",
isbn="978-3-030-69544-6"
}

@inproceedings{tan2019expressingvisualrelationshipslanguage,
      title={Expressing Visual Relationships via Language}, 
      author={Hao Tan and Franck Dernoncourt and Zhe Lin and Trung Bui and Mohit Bansal},
      year={2019},
      
      
      url={https://arxiv.org/abs/1906.07689},
      booktitle={Proceedings of the Annual Meeting of the Association for Computational Linguistics (ACL)}
}

@InProceedings{Shi_2021_CVPR,
    author    = {Shi, Jing and Xu, Ning and Xu, Yihang and Bui, Trung and Dernoncourt, Franck and Xu, Chenliang},
    title={{Learning by Planning}: Language-Guided Global Image Editing},
    booktitle={Proceedings of the IEEE/CVF Conference on Computer Vision and Pattern Recognition (CVPR)},
    month     = {June},
    year      = {2021},
    pages     = {13590-13599}
}

@INPROCEEDINGS{Sushko_2025_CVPR,
  author={Sushko, Peter and Bharadwaj, Ayana and Lim, Zhi Yang and Ilin, Vasily and Caffee, Ben and Chen, Dongping and Salehi, Mohammadreza and Hsieh, Cheng-Yu and Krishna, Ranjay},
  booktitle={Proceedings of the IEEE/CVF Conference on Computer Vision and Pattern Recognition (CVPR)}, 
  title={{RealEdit}: {Reddit} Edits As a Large-scale Empirical Dataset for Image Transformations}, 
  year={2025},
  volume={},
  number={},
  pages={13403-13413},
  doi={10.1109/CVPR52734.2025.01251}}

@inproceedings{Liu_2026_CVPR,
  title={Inter-Edit: First Benchmark for Interactive Instruction-Based Image Editing},
  author={Liu, Delong and Hou, Haotian and Hou, Zhaohui and Huang, Zhiyuan and Han, Shihao and Zhan, Mingjie and Zhao, Zhicheng and Su, Fei},
  booktitle={Proceedings of the IEEE/CVF Conference on Computer Vision and Pattern Recognition},
  year={2026}
}

@InProceedings{Lai_2024_CVPR,
    author    = {Lai, Xin and Tian, Zhuotao and Chen, Yukang and Li, Yanwei and Yuan, Yuhui and Liu, Shu and Jia, Jiaya},
    title={{LISA}: Reasoning Segmentation via Large Language Model},
    booktitle={Proceedings of the IEEE/CVF Conference on Computer Vision and Pattern Recognition (CVPR)},
    month     = {June},
    year      = {2024},
    pages     = {9579-9589}
}

@InProceedings{Wang_2023_CVPR,
    author    = {Wang, Su and Saharia, Chitwan and Montgomery, Ceslee and Pont-Tuset, Jordi and Noy, Shai and Pellegrini, Stefano and Onoe, Yasumasa and Laszlo, Sarah and Fleet, David J. and Soricut, Radu and Baldridge, Jason and Norouzi, Mohammad and Anderson, Peter and Chan, William},
    title={{Imagen Editor and EditBench}: Advancing and Evaluating Text-Guided Image Inpainting},
    booktitle={Proceedings of the IEEE/CVF Conference on Computer Vision and Pattern Recognition (CVPR)},
    month     = {June},
    year      = {2023},
    pages     = {18359-18369}
}

@misc{bai2025qwen3vltechnicalreport,
      title={Qwen3-VL Technical Report}, 
      author={Shuai Bai and Yuxuan Cai and Ruizhe Chen and Keqin Chen and Xionghui Chen and Zesen Cheng and Lianghao Deng and Wei Ding and Chang Gao and Chunjiang Ge and Wenbin Ge and Zhifang Guo and Qidong Huang and Jie Huang and Fei Huang and Binyuan Hui and Shutong Jiang and Zhaohai Li and Mingsheng Li and Mei Li and Kaixin Li and Zicheng Lin and Junyang Lin and Xuejing Liu and Jiawei Liu and Chenglong Liu and Yang Liu and Dayiheng Liu and Shixuan Liu and Dunjie Lu and Ruilin Luo and Chenxu Lv and Rui Men and Lingchen Meng and Xuancheng Ren and Xingzhang Ren and Sibo Song and Yuchong Sun and Jun Tang and Jianhong Tu and Jianqiang Wan and Peng Wang and Pengfei Wang and Qiuyue Wang and Yuxuan Wang and Tianbao Xie and Yiheng Xu and Haiyang Xu and Jin Xu and Zhibo Yang and Mingkun Yang and Jianxin Yang and An Yang and Bowen Yu and Fei Zhang and Hang Zhang and Xi Zhang and Bo Zheng and Humen Zhong and Jingren Zhou and Fan Zhou and Jing Zhou and Yuanzhi Zhu and Ke Zhu},
      year={2025},
      eprint={2511.21631},
      archivePrefix={arXiv},
      primaryClass={cs.CV},
      url={https://arxiv.org/abs/2511.21631}, 
}

@InProceedings{Liu_2023_CVPR,
    author    = {Liu, Chang and Ding, Henghui and Jiang, Xudong},
    title={{GRES}: Generalized Referring Expression Segmentation},
    booktitle={Proceedings of the IEEE/CVF Conference on Computer Vision and Pattern Recognition (CVPR)},
    month     = {June},
    year      = {2023},
    pages     = {23592-23601}
}

@article{shao2024deepseekmathpushinglimitsmathematical,
      title={{DeepSeekMath}: Pushing the Limits of Mathematical Reasoning in Open Language Models}, 
      author={Zhihong Shao and Peiyi Wang and Qihao Zhu and Runxin Xu and Junxiao Song and Xiao Bi and Haowei Zhang and Mingchuan Zhang and Y. K. Li and Y. Wu and Daya Guo},
      year={2024},
      eprint={2402.03300},
      
      url={https://arxiv.org/abs/2402.03300},
      journal={arXiv preprint arXiv:2402.03300}
}

@misc{hu2021loralowrankadaptationlarge,
      title={LoRA: Low-Rank Adaptation of Large Language Models}, 
      author={Edward J. Hu and Yelong Shen and Phillip Wallis and Zeyuan Allen-Zhu and Yuanzhi Li and Shean Wang and Lu Wang and Weizhu Chen},
      year={2021},
      eprint={2106.09685},
      archivePrefix={arXiv},
      primaryClass={cs.CL},
      url={https://arxiv.org/abs/2106.09685}, 
}

@inproceedings{salimans2022progressive,
      title={Progressive Distillation for Fast Sampling of Diffusion Models}, 
      author={Tim Salimans and Jonathan Ho},
      year={2022},
      
      
      url={https://arxiv.org/abs/2202.00512},
      booktitle={International Conference on Learning Representations (ICLR)}
}

@inproceedings{song2023consistency,
      title={Consistency Models}, 
      author={Yang Song and Prafulla Dhariwal and Mark Chen and Ilya Sutskever},
      year={2023},
      
      
      url={https://arxiv.org/abs/2303.01469},
      booktitle={International Conference on Machine Learning (ICML)}
}

@article{luo2023lcm,
      title={{Latent Consistency Models}: Synthesizing High-Resolution Images with Few-Step Inference}, 
      author={Simian Luo and Yiqin Tan and Longbo Huang and Jian Li and Hang Zhao},
      year={2023},
      eprint={2310.04378},
      
      url={https://arxiv.org/abs/2310.04378},
      journal={arXiv preprint arXiv:2310.04378}
}

@inproceedings{fang2023diffpruning,
 author = {Fang, Gongfan and Ma, Xinyin and Wang, Xinchao},
 booktitle = {Advances in Neural Information Processing Systems},
 doi = {10.52202/075280-0731},
 editor = {A. Oh and T. Naumann and A. Globerson and K. Saenko and M. Hardt and S. Levine},
 pages = {16716--16728},
 publisher = {Curran Associates, Inc.},
 title={Structural Pruning for Diffusion Models},
 url = {https://proceedings.neurips.cc/paper_files/paper/2023/file/35c1d69d23bb5dd6b9abcd68be005d5c-Paper-Conference.pdf},
 volume = {36},
 year = {2023}
}

@InProceedings{ma2024deepcache,
    author    = {Ma, Xinyin and Fang, Gongfan and Wang, Xinchao},
    title={{DeepCache}: Accelerating Diffusion Models for Free},
    booktitle={Proceedings of the IEEE/CVF Conference on Computer Vision and Pattern Recognition (CVPR)},
    month     = {June},
    year      = {2024},
    pages     = {15762-15772}
}

@article{selvaraju2024fora,
      title={{FORA}: Fast-Forward Caching in Diffusion Transformer Acceleration}, 
      author={Pratheba Selvaraju and Tianyu Ding and Tianyi Chen and Ilya Zharkov and Luming Liang},
      year={2024},
      eprint={2407.01425},
      
      url={https://arxiv.org/abs/2407.01425},
      journal={arXiv preprint arXiv:2407.01425}
}

@misc{chen2024deltadit,
      title={$\Delta$-DiT: A Training-Free Acceleration Method Tailored for Diffusion Transformers}, 
      author={Pengtao Chen and Mingzhu Shen and Peng Ye and Jianjian Cao and Chongjun Tu and Christos-Savvas Bouganis and Yiren Zhao and Tao Chen},
      year={2024},
      eprint={2406.01125},
      archivePrefix={arXiv},
      primaryClass={cs.CV},
      url={https://arxiv.org/abs/2406.01125}, 
}

@INPROCEEDINGS{liu2025teacache,
  author={Liu, Feng and Zhang, Shiwei and Wang, Xiaofeng and Wei, Yujie and Qiu, Haonan and Zhao, Yuzhong and Zhang, Yingya and Ye, Qixiang and Wan, Fang},
  booktitle={Proceedings of the IEEE/CVF Conference on Computer Vision and Pattern Recognition (CVPR)}, 
  title={{Timestep Embedding Tells}: It’s Time to Cache for Video Diffusion Model}, 
  year={2025},
  volume={},
  number={},
  pages={7353-7363},
  doi={10.1109/CVPR52734.2025.00689}}

@misc{zou2025toca,
      title={Accelerating Diffusion Transformers with Token-wise Feature Caching}, 
      author={Chang Zou and Xuyang Liu and Ting Liu and Siteng Huang and Linfeng Zhang},
      year={2025},
      eprint={2410.05317},
      archivePrefix={arXiv},
      primaryClass={cs.LG},
      url={https://arxiv.org/abs/2410.05317}, 
}

@article{li2026freezeplan,
      title={Freeze What Is Settled, Cache What Is Smooth: Spatial Freezing Keeps Step Caching in Its Low-Error Regime}, 
      author={Baiyan Li and Ganxuan Yang},
      year={2026},
      eprint={2610.34177},
      
      url={https://arxiv.org/abs/2610.34177},
      journal={arXiv preprint arXiv:2610.34177}
}

@InProceedings{ma2026instaedit,
author="Ma, Ning
and Shao, Yangrui",
editor="Favaro, Paolo
and Kukelova, Zuzana
and Maki, Atsuto
and Rohrbach, Anna
and Schindler, Konrad
and Tombari, Federico",
title={{InstaEdit}: Instant Image Editing via Optimized Noise Prediction},
booktitle="Computer Vision -- ECCV 2026",
year="2026",
publisher="Springer Nature Switzerland",
address="Cham",
pages="608--626",
isbn="978-3-032-37324-3"
}

@article{tang2026refadaptdit,
      title={{RefAdapt-DiT}: Adaptive Joint Attention for Reference-Conditioned Diffusion Transformers}, 
      author={Jian Tang and Jiawei Fan and Qiannan Zhou and Qingbin Liu and Jiang Bian and Zang Li},
      year={2026},
      eprint={2609.32415},
      
      url={https://arxiv.org/abs/2609.32415},
      journal={arXiv preprint arXiv:2609.32415}
}

@article{xu2026maskflow,
      title={{MaskFlow}: Precise, Consistent and Seamless Regional Image Editing}, 
      author={Rui Xu and Yang Yong and Shunzi Yang and Ruihao Gong and Chengtao Lv},
      year={2026},
      eprint={2608.06929},
      
      url={https://arxiv.org/abs/2608.06929},
      journal={arXiv preprint arXiv:2608.06929}
}

@INPROCEEDINGS{brooks2023instructpix2pix,
  author={Brooks, Tim and Holynski, Aleksander and Efros, Alexei A.},
  booktitle={Proceedings of the IEEE/CVF Conference on Computer Vision and Pattern Recognition (CVPR)}, 
  title={{InstructPix2Pix}: Learning to Follow Image Editing Instructions}, 
  year={2023},
  volume={},
  number={},
  pages={18392-18402},
  doi={10.1109/CVPR52729.2023.01764}}

@misc{hertz2023prompttoprompt,
      title={Prompt-to-Prompt Image Editing with Cross Attention Control}, 
      author={Amir Hertz and Ron Mokady and Jay Tenenbaum and Kfir Aberman and Yael Pritch and Daniel Cohen-Or},
      year={2022},
      eprint={2208.01626},
      archivePrefix={arXiv},
      primaryClass={cs.CV},
      url={https://arxiv.org/abs/2208.01626}, 
}

@INPROCEEDINGS{mokady2023nulltext,
  author={Mokady, Ron and Hertz, Amir and Aberman, Kfir and Pritch, Yael and Cohen-Or, Daniel},
  booktitle={Proceedings of the IEEE/CVF Conference on Computer Vision and Pattern Recognition (CVPR)}, 
  title={Null-text Inversion for Editing Real Images using Guided Diffusion Models}, 
  year={2023},
  volume={},
  number={},
  pages={6038-6047},
  doi={10.1109/CVPR52729.2023.00585}}

@misc{liu2026ras,
      title={Region-Adaptive Sampling for Diffusion Transformers}, 
      author={Ziming Liu and Yifan Yang and Chengruidong Zhang and Yiqi Zhang and Lili Qiu and Yang You and Yuqing Yang},
      year={2026},
      eprint={2502.10389},
      archivePrefix={arXiv},
      primaryClass={cs.CV},
      url={https://arxiv.org/abs/2502.10389}, 
}

@misc{bai2025qwen25vl,
      title={Qwen2.5-VL Technical Report}, 
      author={Shuai Bai and Keqin Chen and Xuejing Liu and Jialin Wang and Wenbin Ge and Sibo Song and Kai Dang and Peng Wang and Shijie Wang and Jun Tang and Humen Zhong and Yuanzhi Zhu and Mingkun Yang and Zhaohai Li and Jianqiang Wan and Pengfei Wang and Wei Ding and Zheren Fu and Yiheng Xu and Jiabo Ye and Xi Zhang and Tianbao Xie and Zesen Cheng and Hang Zhang and Zhibo Yang and Haiyang Xu and Junyang Lin},
      year={2025},
      eprint={2502.13923},
      archivePrefix={arXiv},
      primaryClass={cs.CV},
      url={https://arxiv.org/abs/2502.13923}, 
}

@inproceedings{tan2026ominicontrol2,
      title={{OminiControl2}: Efficient Conditioning for Diffusion Transformers},
      author={Zhenxiong Tan and Qiaochu Xue and Xingyi Yang and Songhua Liu and Xinchao Wang},
      booktitle={Proceedings of the IEEE/CVF Conference on Computer Vision and Pattern Recognition (CVPR)},
      pages={4256--4265},
      year={2026},
      note={arXiv:2503.08280}
}

@inproceedings{yeh2025xplanner,
      title={{Beyond Simple Edits}: {X-Planner} for Complex Instruction-Based Image Editing},
      author={Chun-Hsiao Yeh and Yilin Wang and Nanxuan Zhao and Richard Zhang and Yuheng Li and Yi Ma and Krishna Kumar Singh},
      booktitle={Proceedings of the AAAI Conference on Artificial Intelligence},
      year={2026},
      note={arXiv:2507.05259}
}

@inproceedings{zhou2025fireedit,
      title={{FireEdit}: Fine-grained Instruction-based Image Editing via Region-aware Vision Language Model},
      author={Jun Zhou and Jiahao Li and Zunnan Xu and Hanhui Li and Yiji Cheng and Fa-Ting Hong and Qin Lin and Qinglin Lu and Xiaodan Liang},
      booktitle={Proceedings of the IEEE/CVF Conference on Computer Vision and Pattern Recognition (CVPR)},
      pages={13093--13103},
      year={2025}
}

@article{liu2025visualrft,
      title={{Visual-RFT}: Visual Reinforcement Fine-Tuning},
      author={Ziyu Liu and Zeyi Sun and Yuhang Zang and Xiaoyi Dong and Yuhang Cao and Haodong Duan and Dahua Lin and Jiaqi Wang},
      year={2025},
      eprint={2503.01785},
      
      url={https://arxiv.org/abs/2503.01785}
,
      journal={arXiv preprint arXiv:2503.01785}
}

@misc{shen2025vlmr1,
      title={VLM-R1: A Stable and Generalizable R1-style Large Vision-Language Model}, 
      author={Haozhan Shen and Peng Liu and Jingcheng Li and Chunxin Fang and Yibo Ma and Jiajia Liao and Qiaoli Shen and Zilun Zhang and Kangjia Zhao and Qianqian Zhang and Ruochen Xu and Tiancheng Zhao},
      year={2025},
      eprint={2504.07615},
      archivePrefix={arXiv},
      primaryClass={cs.CV},
      url={https://arxiv.org/abs/2504.07615}, 
}

@misc{liu2023rectifiedflow,
      title={Flow Straight and Fast: Learning to Generate and Transfer Data with Rectified Flow}, 
      author={Xingchao Liu and Chengyue Gong and Qiang Liu},
      year={2022},
      eprint={2209.03003},
      archivePrefix={arXiv},
      primaryClass={cs.LG},
      url={https://arxiv.org/abs/2209.03003}, 
}

@misc{lipman2023flowmatching,
      title={Flow Matching for Generative Modeling}, 
      author={Yaron Lipman and Ricky T. Q. Chen and Heli Ben-Hamu and Maximilian Nickel and Matt Le},
      year={2023},
      eprint={2210.02747},
      archivePrefix={arXiv},
      primaryClass={cs.LG},
      url={https://arxiv.org/abs/2210.02747}, 
}

@article{wang2004ssim,
      title={Image Quality Assessment: From Error Visibility to Structural Similarity},
      author={Zhou Wang and Alan C. Bovik and Hamid R. Sheikh and Eero P. Simoncelli},
      journal={IEEE Transactions on Image Processing},
      volume={13},
      number={4},
      pages={600--612},
      year={2004}
}

@inproceedings{zhang2018lpips,
      title={The Unreasonable Effectiveness of Deep Features as a Perceptual Metric},
      author={Richard Zhang and Phillip Isola and Alexei A. Efros and Eli Shechtman and Oliver Wang},
      booktitle={Proceedings of the IEEE/CVF Conference on Computer Vision and Pattern Recognition (CVPR)},
      pages={586--595},
      year={2018}
}
}

\clearpage
\pdfbookmark[0]{Supplementary Material}{scope-supplementary}
\section*{Supplementary Material}
\appendix
\setcounter{table}{0}
\renewcommand{\thetable}{S\arabic{table}}
\renewcommand{\theHtable}{supp.\arabic{table}}
\setcounter{figure}{0}
\renewcommand{\thefigure}{S\arabic{figure}}
\renewcommand{\theHfigure}{supp.\arabic{figure}}
\setcounter{equation}{0}
\renewcommand{\theequation}{S\arabic{equation}}
\renewcommand{\theHequation}{supp.\arabic{equation}}

\section{Corpus Composition and Preprocessing}
\label{app:preprocessing}

Given an image and an instruction, the planner predicts a local or
global edit and returns boxes for the region of interest (ROI) whose
tokens need iterative updates (main paper, Sec.~\ref{sec:planner}).
Table~\ref{tab:roi_datasets} lists the editing and grounding supervision
and the held-out diagnostics.

\begin{table*}[t]
\centering
\caption{Actual reviewed corpus and eligible SFT counts. ``Accepted'' covers
all exported splits. ``Inputs'' counts distinct images within each source,
with overlap across sources. Supervised fine-tuning (SFT) excludes nine
over-budget targets from the original 253,050-row training export.
Validation and test columns give the full exported splits. Native masks
take priority when available. IER and RealEdit local masks come from
reviewed image-pair differences.}
\label{tab:roi_datasets}
\footnotesize
\setlength{\tabcolsep}{5pt}
\begin{tabular}{llrrrrr}
\toprule
Source & Target / task role & Accepted & Inputs & Eligible SFT & Validation & Test\\
\midrule
GIER~\papercite{Shi_2020_ACCV} & Native local / global; few weak local
 &30,258&4,274&22,115&3,632&4,511\\
HumanEdit~\papercite{bai2024humanedit} & Native guidance, editing
 &5,406&5,297&5,015&0&390\\
MagicBrush~\papercite{NEURIPS2023_64008fa3} & First-turn native guidance
 &4,778&4,778&4,409&311&58\\
IER~\papercite{tan2019expressingvisualrelationshipslanguage} & Weak local / global editing
 &4,528&2,225&2,448&618&1,461\\
RealEdit~\papercite{Sushko_2025_CVPR} & Weak local / global editing
 &36,199&36,199&26,452&3,874&5,866\\
MA5k-Req~\papercite{Shi_2021_CVPR} & Global retouching
 &23,118&4,950&16,184&2,300&4,634\\
gRefCOCO~\papercite{Liu_2023_CVPR} & Auxiliary region grounding
 &205,585&19,974&175,133&5,373&25,079\\
ReasonSeg~\papercite{Lai_2024_CVPR} & Auxiliary reasoning segmentation
 &4,989&1,194&1,285&339&3,365\\
EditBench natural~\papercite{Wang_2023_CVPR} & Description evaluation only
 &120&120&0&0&120\\
Inter-Edit-Test~\papercite{Liu_2026_CVPR} & Interactive coarse-mask evaluation only
 &5,214&5,103&0&0&5,214\\
\midrule
Corpus-wide total & &320,195&82,745&253,041&16,447&50,698\\
\bottomrule
\end{tabular}
\end{table*}


\paragraph{Dataset roles and exclusions.}
Table~\ref{tab:roi_datasets} counts examples accepted into our reviewed
export. GIER's 30,258 examples include native-mask local edits and global
operations. The 16,699-row exported training pool of local edits with
native masks contains 7,274 GIER, 5,016 HumanEdit, and 4,409 MagicBrush
examples. One HumanEdit target exceeds the shared completion budget,
leaving 16,698 rows eligible for Group Relative Policy Optimization
(GRPO)~\papercite{shao2024deepseekmathpushinglimitsmathematical}, the
reinforcement fine-tuning stage described in
Sec.~\ref{app:training_details}. The broader local-training export
also includes reviewed image-pair differences from IER and RealEdit and
from a few GIER cases without a usable native guide.

The exported training partitions contain 32,311 global examples and 176,418
grounding examples. The latter consists of 175,133 gRefCOCO and 1,285 ReasonSeg
queries and is not counted as editing-instruction supervision. Multiple
referenced objects are unioned; no-target gRefCOCO queries remain in native
metadata rather than becoming empty-box ROI training targets. Inter-Edit's
5,214 accepted test examples use human coarse masks and remain outside
training; some are ambiguous without an interactive user mask. EditBench's
120 natural-image cases include region descriptions and remain a separate
description-based evaluation pool. These distinctions are retained even when
their masks look visually similar.

We record mask provenance per example. We use only the first-turn source
image and human guidance from MagicBrush. An alpha (opacity) value below
127 marks editable pixels. A binary-mask fallback requires verifying the
file is a mask. HumanEdit marks pixels with mask value exactly zero as
editable. GIER's COCO-style run-length encoding (RLE) stores the lengths
of alternating background and foreground runs in column-major
order.\footnote{\href{https://github.com/cocodataset/cocoapi/blob/master/PythonAPI/pycocotools/mask.py}{COCO mask encoding}.}
We decode and union the selected masks, retaining all native components
under the recorded grouping rule. The corpus excludes large synthetic
editing collections. Camera provenance was not independently certified
for every source image.

\paragraph{Adaptive difference candidate.}
To estimate a weak mask, we check that the source and target aspect ratios
agree within 0.5\% and resize to a shared grid with maximum side length
1,024 pixels. The detector can align the target using scale-invariant
feature transform (SIFT) matches and a partial-affine transform with
limited scale and rotation, or a small phase-correlation translation.
It accepts registration only when the residual decreases on putatively
unchanged pixels and enough valid overlap remains.

Let $x$ and $x'$ be the resized source and target. The target
$\widetilde{x}'$ is $x'$ mapped to the source frame if registration
is accepted, and $x'$ otherwise.
A valid pixel location $u$ has image data from both views. The operator
$*$ denotes spatial convolution, applied separately to each red, green,
and blue (RGB) channel. The Gaussian kernel $G_s$ has standard deviation
$s$ in working pixels. The fine scale $s_f=0.65$ captures localized
changes, and the coarse scale $s_c=2.0$ emphasizes changes that persist
after stronger smoothing. The change score at $u$ is
\begin{equation}
 d(u)=\max_{s\in\{s_f,s_c\}}
 \left\|(G_s*x)(u)-(G_s*\widetilde{x}')(u)\right\|_\infty.
 \label{eq:change_map}
\end{equation}
In Eq.~\eqref{eq:change_map}, the infinity norm $\|\cdot\|_\infty$ takes
the largest absolute channel difference at one scale. The outer maximum
selects the larger of the two scale scores, in RGB intensity levels.

We estimate background variation from the lowest 35\% of valid scores,
including ties at the cutoff. Let $\mu_0$ be their median and $a_0$ their
median absolute deviation (MAD), the median of the absolute differences
from $\mu_0$. The low threshold $\tau_l$ proposes weak support. The high
threshold $\tau_h$ supplies strong seeds. The operator $\max$ takes the
larger value. The operator $\operatorname{clip}(z,L,U)$ returns $z$ inside
$[L,U]$ and the nearest endpoint outside, with lower bound $L$ and
upper bound $U$. The thresholds are
\begin{align}
 \tau_l&=\operatorname{clip}(\mu_0+4\max(a_0,1),4,30),
 \label{eq:diff_low}\\
 \tau_h&=\max\{1.4\tau_l,
          \operatorname{clip}(\mu_0+8\max(a_0,1),14,64)\}.
 \label{eq:diff_high}
\end{align}
The term $\max(a_0,1)$ floors the dispersion at one intensity level.
Equation~\eqref{eq:diff_low} bounds the low cutoff. Equation~\eqref{eq:diff_high}
keeps the high cutoff at or above $1.4\tau_l$. We retain a connected
component of weak pixels if it has a coherent strong seed or sufficient
coarse-scale support. This second test can retain a separate subtle
recoloring that persists after smoothing. The working minimum component
area is nine pixels. To measure stability, we perturb the thresholds by
$\pm20\%$ and record mask intersection over union (IoU), the fraction
of the combined area that overlaps.

\paragraph{Stable classical candidate and branch selection.}
The classical branch can remove a per-channel offset fitted on the
least-changed half of the image when the largest absolute channel offset
is between 1 and 8 RGB levels. It flags this correction for review. The
sensitive branch keeps the original channel levels to preserve requested
brightness or color changes. Let $d_c$ be the collection of valid-pixel
scores from the same channel-wise comparison at Gaussian scale 0.7
after any offset correction. The classical threshold $\tau_c$ is
\[
 \tau_c=\max\bigl(12,\operatorname{median}(d_c)
                   +4\max(\operatorname{MAD}(d_c),1)\bigr).
\]

If the sensitive branch has accepted a registration, we use its mask alone.
Otherwise the classical mask is retained when its perturbation IoU is at
least 0.70 and its native-resolution support has at least
$\max(9,\operatorname{round}(0.0002HW))$ pixels, where $H$ and $W$
are the native source image height and width and $\operatorname{round}$
rounds to the nearest integer. Empty, tiny, unstable, or
differently aligned classical masks fall back to the sensitive candidate.
A separate weak component can be restored on clean background, away from
the classical support, if it passes the recorded area and coarse-score
checks. For each accepted weak mask we retain its diagnostics and review
status so the record indicates whether it received individual human
inspection. Training uses the resulting exported mask and geometry.

\paragraph{Split and eligibility accounting.}
We link examples that share a dataset's source-family identifier, a
COCO image ID when available, or an exact image hash. The hash uses
SHA-256 over the dimensions and RGB pixels after applying the image's
orientation metadata. Each connected family goes into one split, with
test taking priority over validation and validation over training.
We verify that exact image hashes and family identifiers are disjoint
across the planner's training, validation, and test splits.

The original train/validation/test exports contain respectively
253,050/16,447/50,698 examples and 60,347/6,884/15,514 distinct input images.
The training budget intersection excludes nine targets: one HumanEdit,
one IER, and seven RealEdit records. The nine exclusions are distinct from
quarantine decisions made during preprocessing. Counts of distinct training
images after those nine exclusions are not inferred from the pre-budget
inventory. Per-source distinct-image counts can overlap and do not sum to
the corpus-wide count of 82,745.

\section{Planner Training and Evaluation}
\label{app:training_details}

The planner first learns to predict scope and boxes from the image and
text in the supervised corpus (Sec.~\ref{app:preprocessing}). SFT minimizes
cross-entropy on the completion tokens, doubling the weight of coordinate
tokens. GRPO then refines local plans by comparing rewards for the same
input (main paper, Sec.~\ref{sec:planner}). Table~\ref{tab:training_config}
lists both stages' settings.

\begin{table}[t]
\centering
\caption{Primary planner training configuration. The SFT count covers the
eligible supervised fine-tuning corpus. The GRPO count gives the pool of
local edits with native masks eligible for Group Relative Policy Optimization.}
\label{tab:training_config}
\footnotesize
\setlength{\tabcolsep}{4pt}
\begin{tabular}{@{}p{.46\columnwidth}p{.50\columnwidth}@{}}
\toprule
Item & Recorded setting\\
\midrule
Base & Qwen3-VL-4B-Instruct\\
Language LoRA & rank 32, scale $\alpha=64$, dropout 0\\
Target modules & Attention query/key/value/output and feed-forward gate/up/down projections\\
Base / saved adapter precision & BF16 / FP32\\
Image pixel budget & $256^2$ to $640^2$\\
Prompt / total tokens & 2,048 / 4,096\\
Compact / native completion cap & 1,024 / 2,048\\
Maximum boxes & 64\\
Coordinate token loss weight & 2\\
SFT data / effective batch & 253,041 / 48\\
SFT updates / learning rate & 5,272 / $10^{-4}$\\
SFT optimizer / weight decay & AdamW / 0.01\\
Warm-up / schedule & 3\% / cosine\\
Native-local rows eligible for GRPO & 16,698\\
Sampled completions per GRPO prompt & 4\\
GRPO updates / learning rate & 800 / $3\times10^{-6}$\\
GRPO ratio clip / KL weight / global-anchor weight & 0.2 / 0.03 / 0.1\\
Training seed & 20261012\\
\bottomrule
\end{tabular}
\end{table}

The matched backbones start from TainU's
RePlan-Qwen2.5-VL-7B\footnote{\href{https://huggingface.co/TainU/RePlan-Qwen2.5-VL-7B}{TainU/RePlan-Qwen2.5-VL-7B on Hugging Face}.}
and Qwen's
Qwen3-VL-4B-Instruct\footnote{\href{https://huggingface.co/Qwen/Qwen3-VL-4B-Instruct}{Qwen/Qwen3-VL-4B-Instruct on Hugging Face}.}.
Low-rank adaptation (LoRA) learns updates to the language projections of
the frozen base~\papercite{hu2021loralowrankadaptationlarge}. The base
uses bfloat16 (BF16). We save the adapter in 32-bit floating point (FP32)
and merge it into the base for the reported inference. The run contracts
record the model revisions and export hashes.

\paragraph{Supervised fine-tuning objective.}
For input image $x$ and text $p$, let $y=(y_1,\ldots,y_T)$ be the $T$
tokens of the target JSON answer, including its end token
(Sec.~\ref{app:projection_contract}). The planner's distribution
$\pi_\theta$, parameterized by $\theta$, gives the probability of token
$y_t$ conditioned on $x$, $p$, and earlier answer tokens $y_{<t}$.
The token weight $w_t$ is
2 if the token overlaps a numeric box coordinate and 1 otherwise.
Prompt tokens are omitted from the per-example loss
\[
 \ell_{\rm SFT}(x,p,y)=
 -\frac{\sum_{t=1}^{T} w_t\log\pi_\theta(y_t\mid x,p,y_{<t})}
        {\sum_{t=1}^{T} w_t}.
\]
Full coverage means SFT processes each eligible row once. Each update
averages the per-example losses multiplied by their row weights.
Within a loss group and dataset, each row's label reliability (0.5
for reviewed image-pair differences and 1 otherwise) is divided by
the number of queries on that image. The dataset's share of the
group's loss mass is proportional to the sum of those adjusted
reliabilities divided by the square root of its distinct-image count.
Within each dataset, the adjusted reliabilities distribute that share
among rows. The overall loss mass is 52.5\% native-local, 17.5\%
weak-local, 15\% global, and 15\% grounding.

\paragraph{GRPO objective and global anchor.}
GRPO starts from the validation-selected SFT adapter and keeps a frozen
copy as the reference. It draws prompts from the shuffled native-local
pool for the update count in Table~\ref{tab:training_config}. The
rollout policy (the planner before the current update) samples four
completions per prompt. For each untruncated completion $i$, $r_i$
is the reward from main-paper Eq.~(\ref{eq:roi_reward}), $\bar r_i$
is the mean reward of the untruncated completions for its prompt, and
$\sigma_{\rm batch}$ is the reward standard deviation over all
untruncated completions in the update batch. The relative advantage is
$A_i=(r_i-\bar r_i)/(\sigma_{\rm batch}+10^{-6})$.

Let $\mathcal T$ be the set of token positions $(i,t)$ from the
untruncated completions, where $t$ indexes the generated token within
completion $i$. Let $p_{\theta,it}$, $p_{{\rm old},it}$, and
$p_{{\rm ref},it}$ be the probabilities of that token under the current,
rollout, and frozen reference policies, each conditioned on the input
and preceding generated tokens and evaluated at the rollout temperature.
The probability ratio is $\rho_{it}=p_{\theta,it}/p_{{\rm old},it}$ and
its clipped value is $\rho^{\rm clip}_{it}
=\operatorname{clip}(\rho_{it},1-\varepsilon,1+\varepsilon)$.
For the sampled Kullback--Leibler (KL) penalty, set
$\Delta_{it}=\log(p_{{\rm ref},it}/p_{\theta,it})$ and
$k_{it}=\exp(\Delta_{it})-\Delta_{it}-1$.
Our GRPO implementation~\papercite{shao2024deepseekmathpushinglimitsmathematical}
minimizes a token-averaged clipped loss with an added supervised term.
\[
 \begin{aligned}
 \ell_{it}&=\beta k_{it}-\min\bigl(\rho_{it}A_i,\rho^{\rm clip}_{it}A_i\bigr),\\
 \mathcal L_{\rm GRPO}&=
 \frac{\sum_{(i,t)\in\mathcal T}\ell_{it}}{\max(1,|\mathcal T|)}
 +\gamma\,\mathcal L_{\rm anchor}.
 \end{aligned}
\]
Here $|\mathcal T|$ counts retained tokens. The clip width is
$\varepsilon=0.2$, the KL weight is $\beta=0.03$, and the global-anchor
weight is $\gamma=0.1$. The global anchor $\mathcal L_{\rm anchor}$
averages $\ell_{\rm SFT}$ on labeled global edits from the training split
at each update. Their targets specify global scope and the full-frame
box. This supplies whole-image supervision while the reward is computed
on local prompts. In main-paper Table~\ref{tab:planner_results}, global-scope
accuracy is 83.7\% after SFT and 92.0\% after the complete GRPO stage.

\subsection{Localization reward definitions}
Let $P=\{p_i\}$ and $G=\{g_j\}$ be predicted and target box sets, indexed
by $i$ and $j$. For any box set $A$, $U(A)$ is its spatial union.
$\operatorname{IoU}(p_i,g_j)$ is the intersection area divided by the
union area of that pair. A matching $\pi$ pairs boxes one-to-one,
$g$ denotes a target box, and $M$ is the foreground of the binary
native mask. The notation $|\cdot|$ counts boxes in $P$ and $G$ and
measures area for regions. For $R_M$, we rasterize $U(P)$ on the
native mask grid and count pixels.
\begin{align}
 J_{\cup}&=\frac{|U(P)\cap U(G)|}{|U(P)\cup U(G)|},
 \label{eq:reward_union_iou}\\
 J_{\rm match}&=\frac{\max_{\pi}\sum_{(i,j)\in\pi}
             \operatorname{IoU}(p_i,g_j)}{\max(|P|,|G|)},
 \label{eq:reward_matched_iou}\\
 C_{\min}&=\min_{g\in G}\frac{|U(P)\cap g|}{|g|},\qquad
 R_M=\frac{|U(P)\cap M|}{|M|}.
 \label{eq:reward_coverage}
\end{align}
Union IoU $J_{\cup}$ measures overall overlap. Hungarian assignment
maximizes the summed IoU for $J_{\rm match}$, whose denominator
penalizes unmatched boxes. The minimum target coverage $C_{\min}$
tracks the least-covered target box so a missed small component lowers
the score. Native-mask recall $R_M$ is the fraction of annotated edit
pixels covered. 

\subsection{Localization evaluation protocol}
\label{app:loc_protocol}
The fixed validation and test subsets contain 950 and 2,520 examples. The
validation subset comprises 600 native-local, 150 global, 100 weak-local,
and 100 grounding examples. To select checkpoints, we use
\[
 0.50J_{\cup}+0.25F1_{0.5}+0.15C_{\min}+0.10\mathbf{1}[\hat q=q].
\]
Here $J_{\cup}$ and $C_{\min}$ are the union IoU and minimum target
coverage. We compute $F1_{0.5}$ by matching as many box pairs as possible
at IoU at least 0.5, then taking the harmonic mean of the matched
fractions of predicted and target boxes. The indicator
$\mathbf{1}[\hat q=q]$ is one when predicted scope $\hat q$ matches
target scope $q$ and zero otherwise. We average the score within each
native-local editing source, then give each source equal weight.

For the held-out comparison in main-paper Sec.~\ref{sec:planner_benchmark}, the
native-local test pool has 1,100 examples and the global pool has 300.
We assess output validity and global-scope accuracy separately from local overlap.
Weak-local, grounding, interactive-mask, and description-based items remain
separate diagnostic pools. We evaluate native RePlan through its original
prompt and plan interface. We use forced compact-interface outputs only to
diagnose format transfer.

\section{Editor Integration and Runtime}
\label{app:editor_protocol}
\method\ uses RegionE's regional sampler to process an output grid of
image tokens~\papercite{chen2025regioneadaptiveregionawaregeneration}.
On the local route, the planner's boxes assign tokens to edited and
unedited regions before sampling (main paper, Sec.~\ref{sec:roi_regione}).
We reapply this partition after each full-context refresh, a step that
processes the whole grid.

The primary configuration keeps the editor's guidance active through
the final steps. Where used, classifier-free guidance (CFG) combines
conditional and unconditional predictions.\footnote{Ho and Salimans,
\href{https://arxiv.org/abs/2207.12598}{\emph{Classifier-Free Diffusion Guidance}}.}
RegionE's Adaptive Velocity Decay Cache (AVDCache) reuses and rescales
the editor's predicted rate of change for edited tokens while the
estimated reuse error is within tolerance (main paper,
Sec.~\ref{sec:prelim}).

Invalid outputs, global plans, and local plans covering at least 90\% of
the image fall back to the released implementation, called native
RegionE, with its own region discovery, schedule, and cache. Planner time
counts on both routes (main paper, Sec.~\ref{sec:fallback}).

\subsection{Output and projection contract}
\label{app:projection_contract}
For a source image and text edit instruction, the compact planner
returns one JSON object with two keys.
\texttt{scope} is \texttt{local} for a spatially confined edit or
\texttt{global} for a whole-image edit. \texttt{boxes} lists
rectangles $[x_{\min},y_{\min},x_{\max},y_{\max}]$ with the upper-left
corner first. Horizontal $x$ and vertical $y$ are integers in $[0,1000]$
relative to the source width and height, respectively. A global plan
contains only the full-image box $[0,0,1000,1000]$. The parser requires
strictly ordered corners and rejects duplicate, malformed, out-of-range,
or truncated outputs.

The fallback check measures the undilated box union on a fixed
$256\times256$ grid. For local execution, we map that union through
the editor's resize, crop, padding, and packing transforms, preserving
its coordinate frame and token order. We include every touched token
and add a two-token halo on the actual packed output grid. The expanded
region is the safe ROI.

\subsection{Schedules and accounting}
Between refreshes, the sampler advances unedited tokens using the last
full-context velocity (main paper, Sec.~\ref{sec:roi_regione}, for the
transport error and refresh placement). Native RegionE's Adaptive Region Partition (ARP) compares each token in
an early output estimate with its counterpart in the source. A cosine
similarity above the ARP threshold marks the token as unedited. AVDCache
recomputes velocity when its estimated cumulative reuse error exceeds a
separate threshold (RegionE paper,
Secs.~4 and 5.1~\papercite{chen2025regioneadaptiveregionawaregeneration}).

\subsection{Compact local route on Qwen-Image-Edit}
\label{app:qwen_local_route}
Visual-conditioning token pruning (VTP) optionally drops selected
visual prompt tokens outside the protected ROI
(Sec.~\ref{sec:roi_ocvtp} and main-paper Sec.~\ref{sec:roi_vtp_main}). For Step1X-Edit and Qwen-Image-Edit, the abstract reports speedups
with VTP and Sec.~\ref{sec:iie_benchmark} reports speedups with
full conditioning. The cached planner predictions identify 415 GEdit-Bench pairs with a
valid local plan and undilated ROI coverage below 90\%. We compare
vanilla (dense) Qwen-Image-Edit, native RegionE, and \method\ with full
visual conditioning on matched case IDs, excluding runtime fallbacks.

For the 415-pair local subset in Table~\ref{tab:qwen_local_route}, the
ratio of native RegionE's 48.30\,s to \method's 27.55\,s is
$1.75\times$. The $3.96\times$ end-to-end speedup over vanilla is about
85\% of the idealized $28/6\approx4.67\times$ schedule ceiling
(main-paper Sec.~\ref{sec:full_step_bound}). The ceiling assumes
uniform step costs and excludes planner overhead. On this subset,
\method's PSNR is 2.12\,dB below native RegionE's, compared with a
1.45\,dB gap over the full benchmark.

\begin{table}[t]
\centering
\caption{Qwen-Image-Edit on the compact local route (415 eligible pairs).
Latencies are means in seconds. Speedup is the ratio of mean vanilla
latency to mean total method latency on the same subset.}
\label{tab:qwen_local_route}
\begingroup
\scriptsize
\setlength{\tabcolsep}{1.5pt}
\begin{tabularx}{\columnwidth}{@{}l*{7}{>{\centering\arraybackslash}X}@{}}
\toprule
Method & PSNR & SSIM & LPIPS & $T_{\rm ROI}$ & $T_{\rm edit}$ &
$T_{\rm total}$ & Speedup \\
\midrule
Vanilla        & $\infty$ & 1.0000 & 0.0000 & 0.00 & 109.06 & 109.06 & $1.00\times$ \\
Native RegionE & 34.10    & 0.9645 & 0.0270 & 0.00 &  48.30 &  48.30 & $2.26\times$ \\
SCOPE (no VTP) & 31.98    & 0.9438 & 0.0422 & 1.05 &  26.50 &  27.55 & $3.96\times$ \\
\bottomrule
\end{tabularx}
\endgroup
\end{table}

\section{Optional ROI-Protected Visual-Token Pruning}
\label{sec:roi_ocvtp}
Visual prompt tokens carry source-image context to the editing transformer.
We adapt object-centric vision token pruning
(OC-VTP)~\papercite{li2026objectcentricvisiontokenpruning}, developed for
LLaVA embeddings, using a projection for Qwen2.5-VL visual prompt
embeddings. We project the safe ROI from Sec.~\ref{app:projection_contract}
onto the visual-conditioning grid and keep every intersecting token.

Let $\mathcal V$ be the set of visual-conditioning tokens,
$\mathcal P\subseteq\mathcal V$ the tokens intersecting the projected
safe ROI, and $\mathcal S\subseteq\mathcal V$ the required special or
global tokens. Let $B$ be the requested visual-token budget and $B'$
the number of available places after reserving protected and required
tokens. The retained set $\mathcal K$ is
\begin{equation}
 \begin{split}
 \mathcal K&=\mathcal P\cup\mathcal S\cup
 \operatorname{Select}_{\rm OC\text{-}VTP}
       (\mathcal V\setminus(\mathcal P\cup\mathcal S),B'),\\
 B'&=\max(0,B-|\mathcal P\cup\mathcal S|).
 \end{split}
 \label{eq:protected_vtp}
\end{equation}
The count $|\mathcal P\cup\mathcal S|$ includes each reserved token once.
The maximum floors the remaining budget at zero. From the unreserved
set $\mathcal V\setminus(\mathcal P\cup\mathcal S)$,
$\operatorname{Select}_{\rm OC\text{-}VTP}$ takes up to $B'$ tokens in
rank order. We use full conditioning when reserved tokens exceed $B$
or the edit falls back. The retained fraction can vary by case.

We keep all text tokens and required attention connections. Gathered
visual tokens keep their positions and image associations, and downstream
layers must accept irregular token subsets. Since pruning follows visual
encoding, its savings apply to downstream computation.

\paragraph{Applicability to FLUX.}
FLUX.1 Kontext appends reference latents from its variational autoencoder
(VAE) to the target tokens~\papercite{fluxkontext}. Pruning that
conditioning sequence requires a separate selector and quality evaluation.


\section{Additional Qualitative Comparisons}
\label{app:qualitative}

\begin{figure*}[p]
  \centering
  \includegraphics[width=\textwidth,height=.925\textheight,keepaspectratio]{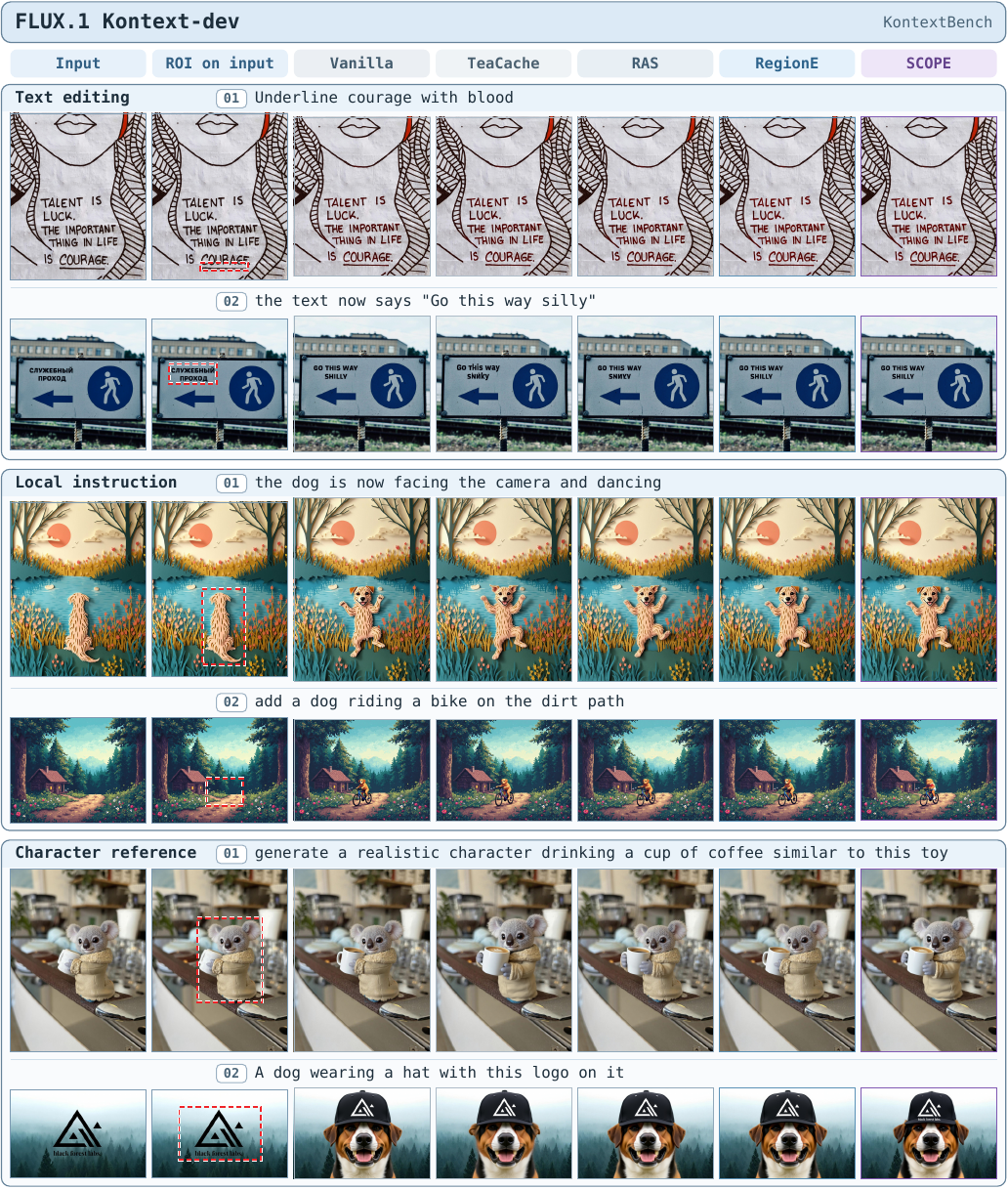}
  \caption{\textbf{Qualitative comparisons on FLUX.1 Kontext-dev.}
  The six selected KontextBench cases cover text editing, local instruction
  editing, and character reference. \method\ retains full conditioning.
  Red dashes mark the predicted ROI.}
  \label{fig:qual_flux}
\end{figure*}

\begin{figure*}[p]
  \centering
  \includegraphics[width=\textwidth,height=.91\textheight,keepaspectratio]
    {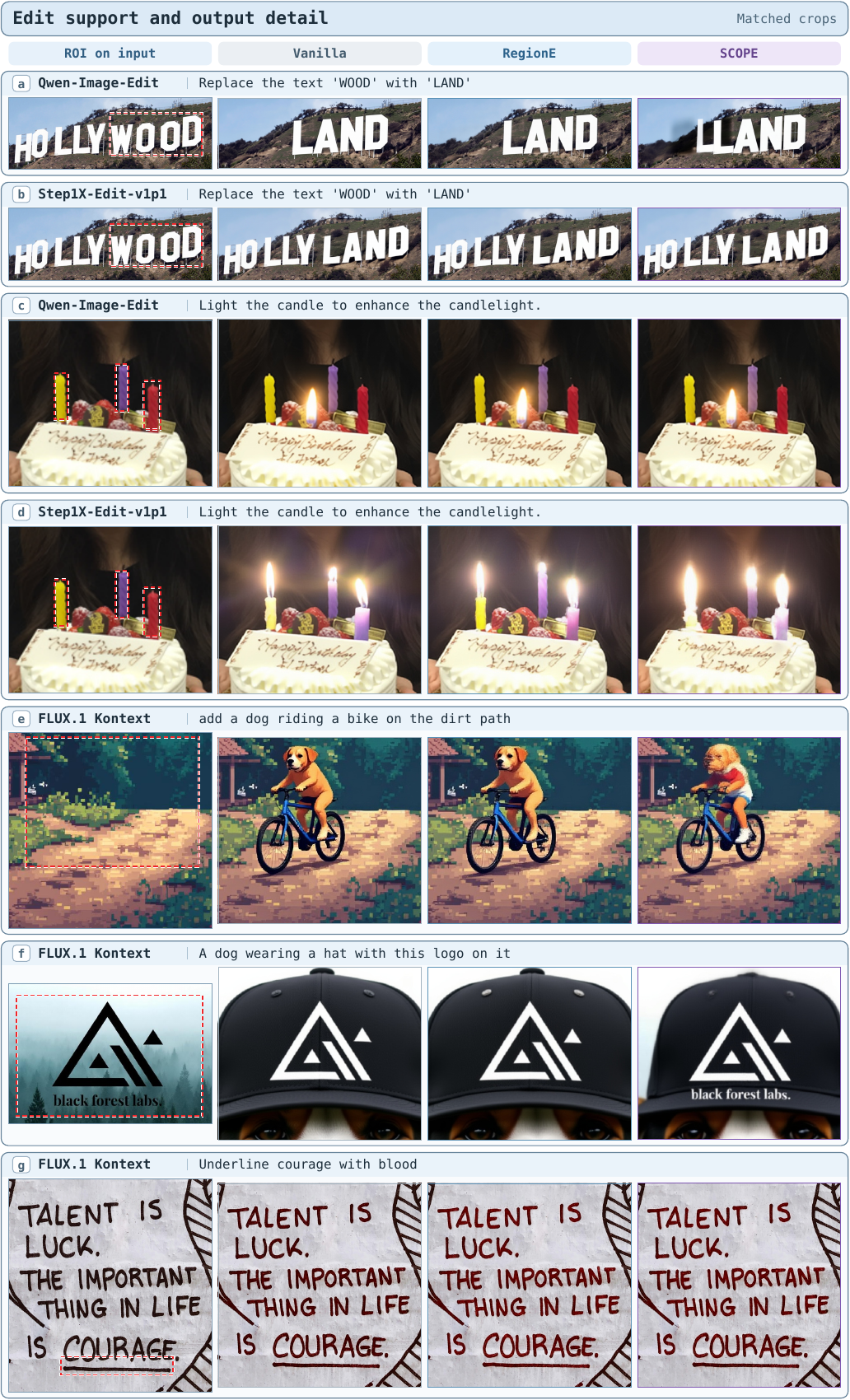}
  \caption{\textbf{Edit support and output detail.}
  (a,b) Sign edits and (c,d) candle edits on Qwen and Step1X. The
  planner identifies the candles; Qwen places a flame between them,
  while Step1X places flames at the existing candle locations.
  (e--g) FLUX bicycle, logo, and underline edits. Red boxes show the
  saved ROI predictions.}
  \label{fig:qual_details}
\end{figure*}

Figs.~\ref{fig:qual_step1x}, \ref{fig:qual_qwen}, and \ref{fig:qual_flux}
show two selected cases per illustrated task for the three editors in
main-paper Table~\ref{tab:editing_benchmark}. We focus on the local route because
fallback cases use native RegionE. Qwen-Image-Edit and Step1X-Edit use the
same GEdit-Bench image--instruction pairs. Within each row, the methods
share the editor checkpoint, source image, instruction, generation seed,
and any reference inputs. The overview figures show full frames and mark
the predicted ROI in red.
Fig.~\ref{fig:qual_details} enlarges the regions discussed below.

Vanilla is the dense editor. \method\ uses the predicted ROI to guide
regional execution with full conditioning. \method\ $+$ VTP also prunes
visual conditioning tokens while protecting the ROI. We show this variant
for Qwen and Step1X; the FLUX comparison uses full conditioning.

\paragraph{Edit scope depends on the editor.}
The sign edit in Fig.~\ref{fig:qual_details}(a) asks to replace
\texttt{WOOD} with \texttt{LAND} while retaining \texttt{HOLLY}. The
planner boxes only the suffix, but vanilla Qwen and native RegionE
rewrite the whole sign as \texttt{LAND}. The \mbox{\method} output also
loses the prefix, leaving a dark smear to the left of \texttt{LAND} and an
extra letter-like stroke. With the same input, instruction, and ROI,
vanilla Step1X and \method\ preserve \texttt{HOLLY} and render the new
suffix (Fig.~\ref{fig:qual_details}(b)). The Qwen output with VTP also
drops letters (Fig.~\ref{fig:qual_qwen}, Text change~02). The final
images show the scope error in Qwen, while the planner's box localizes
the requested suffix.

\paragraph{Planner grounding in the candle edit.}
The \method\ planner marks the three existing candles
(Fig.~\ref{fig:qual_details}(c)). Vanilla Qwen and the regional variants
shown place a flame between the yellow and purple candles, leaving the
existing wicks unlit. The planner thus locates the intended objects even
when Qwen applies the edit elsewhere. On the same input, vanilla Step1X
and \method\ place flames at the existing candle locations
(Fig.~\ref{fig:qual_details}(d)). This contrast motivates using the
predicted ROI as an explicit spatial condition when the editor's default
edit misses the target.

\paragraph{Visual differences from vanilla.}
In the bicycle edit (Fig.~\ref{fig:qual_details}(e)), all shown
methods put a dog on a bicycle on the dirt path. \method\ renders a
different outfit. The logo request asks for a new scene with a dog
wearing a hat carrying the supplied logo (Fig.~\ref{fig:qual_details}(f)
and Fig.~\ref{fig:qual_flux}). The planner produced a local box on the
reference logo and the request took the local route. The box locates
content in the source image, and the hat's location in the generated
scene is unconstrained by that box. The \method\ sample shows the
graphic mark and legible \texttt{black forest labs.}

\paragraph{A correct ROI does not fix edit scope.}
In Fig.~\ref{fig:qual_details}(g), the ROI isolates the underline beneath
\texttt{COURAGE}, but \method\ reddens lettering across the inscription,
as do vanilla FLUX and native RegionE. The plan is available before
denoising and fixes the token partition. Regional execution begins after
two dense steps: tokens inside the support retain iterative updates,
while outside tokens are transported rather than frozen. Full-context
refreshes and final smoothing can still change pixels outside the box.
The box controls computation and optional pruning.

\paragraph{ROI as a spatial condition.}
In the sign, candle, and underline examples, some editors change
content outside the region correctly identified by the planner. The
predicted ROI already guides regional computation and determines which
visual tokens VTP protects. Using the ROI as an explicit conditioning
input is a promising way to direct edits to the intended region and
help preserve surrounding content.

\begin{figure*}[p]
  \centering
  \includegraphics[page=1,width=\textwidth,height=.925\textheight,keepaspectratio]{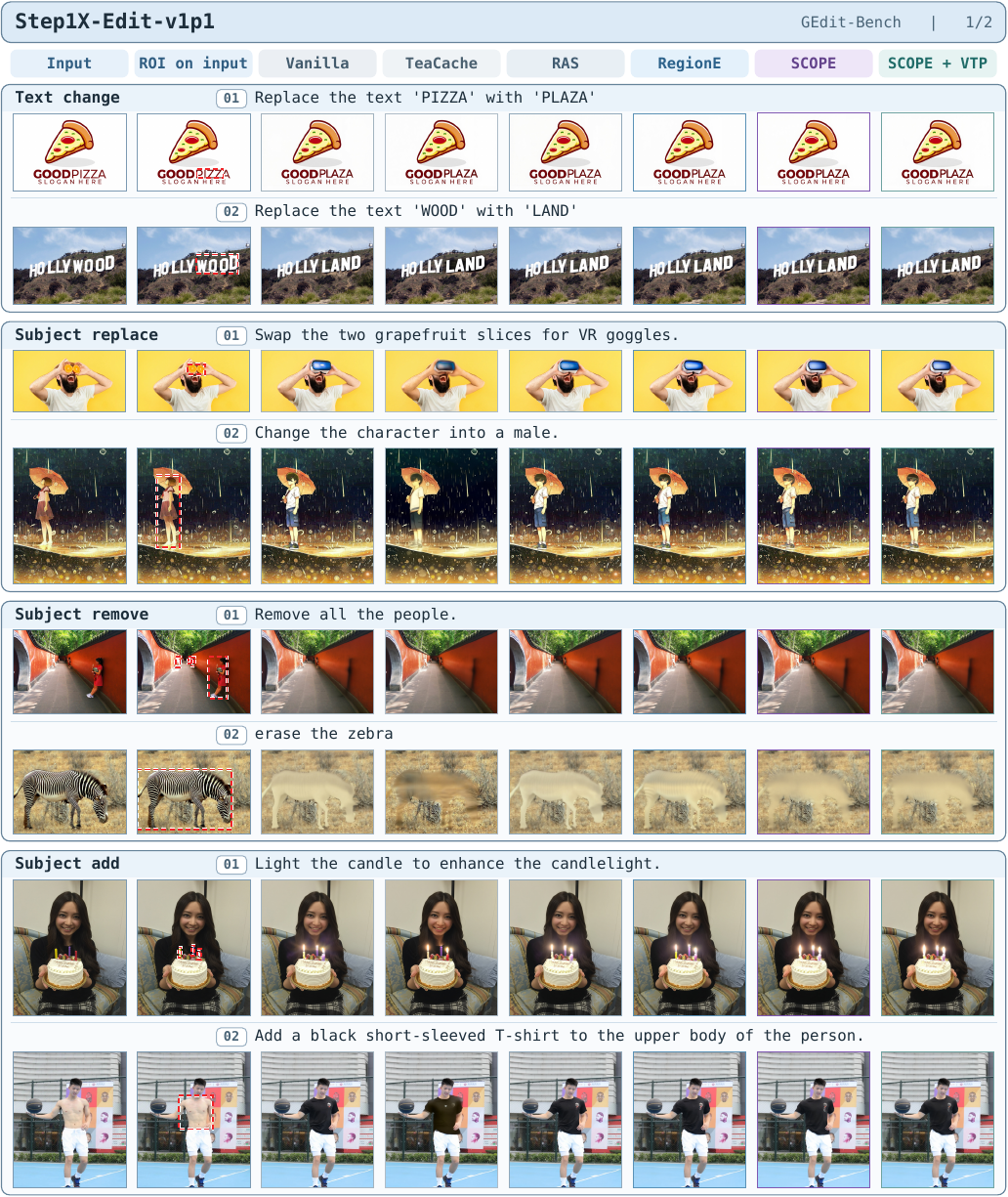}
  \caption{\textbf{Qualitative comparisons on Step1X-Edit-v1p1.}
  Part~1 shows text change and subject replacement, removal, and addition
  on GEdit-Bench. The two rows in each group show different source images
  and their original instructions. The first two columns show the source
  image and the predicted ROI, marked with red dashes.}
  \label{fig:qual_step1x}
\end{figure*}

\begin{figure*}[p]
  \ContinuedFloat
  \centering
  \includegraphics[page=2,width=\textwidth,height=.925\textheight,keepaspectratio]{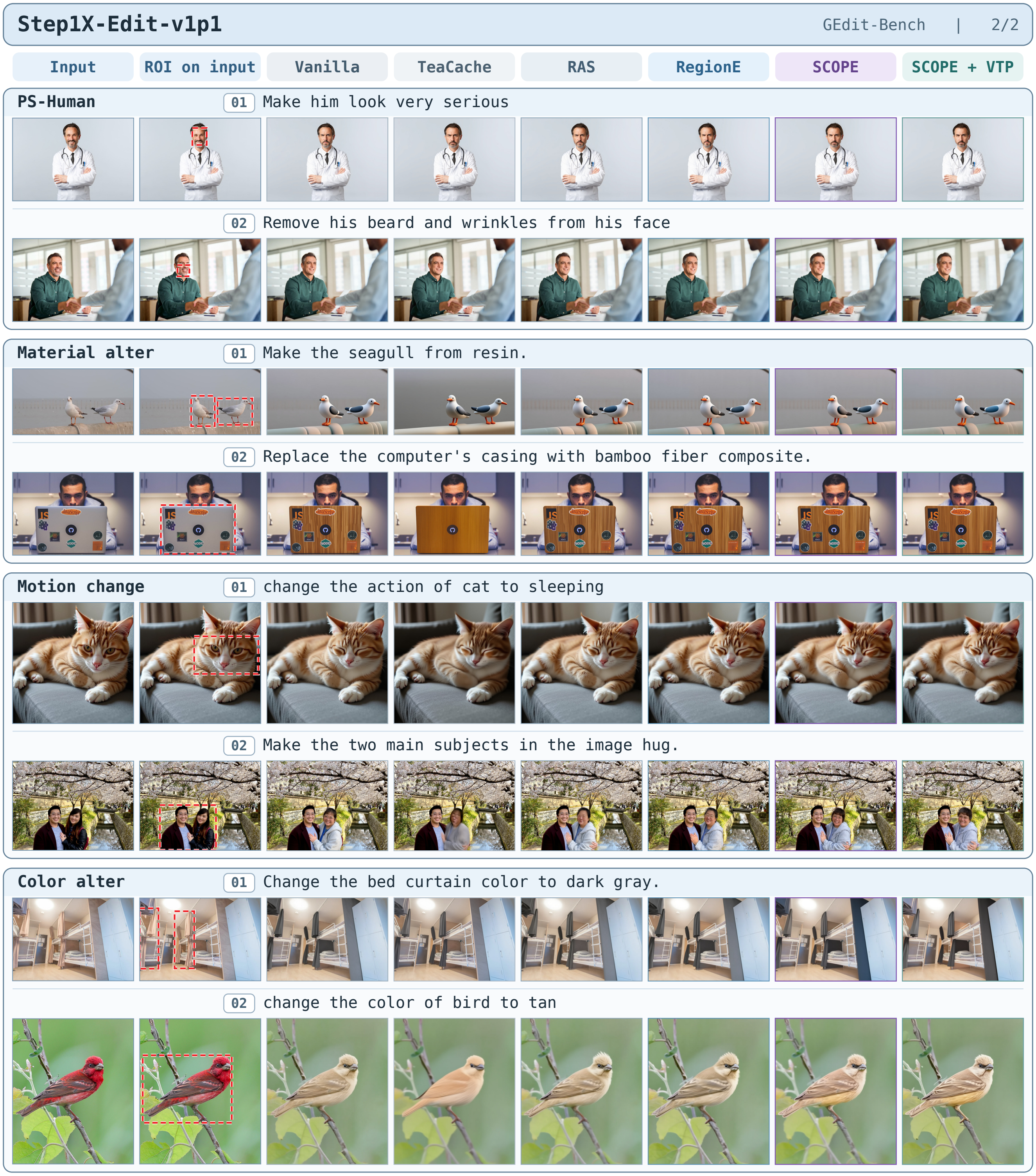}
  \caption[]{\textbf{Qualitative comparisons on Step1X-Edit-v1p1 (continued).}
  Part~2 shows human edits (PS-Human), material alteration, motion change,
  and color alteration.}
\end{figure*}

\begin{figure*}[p]
  \centering
  \includegraphics[page=1,width=\textwidth,height=.925\textheight,keepaspectratio]{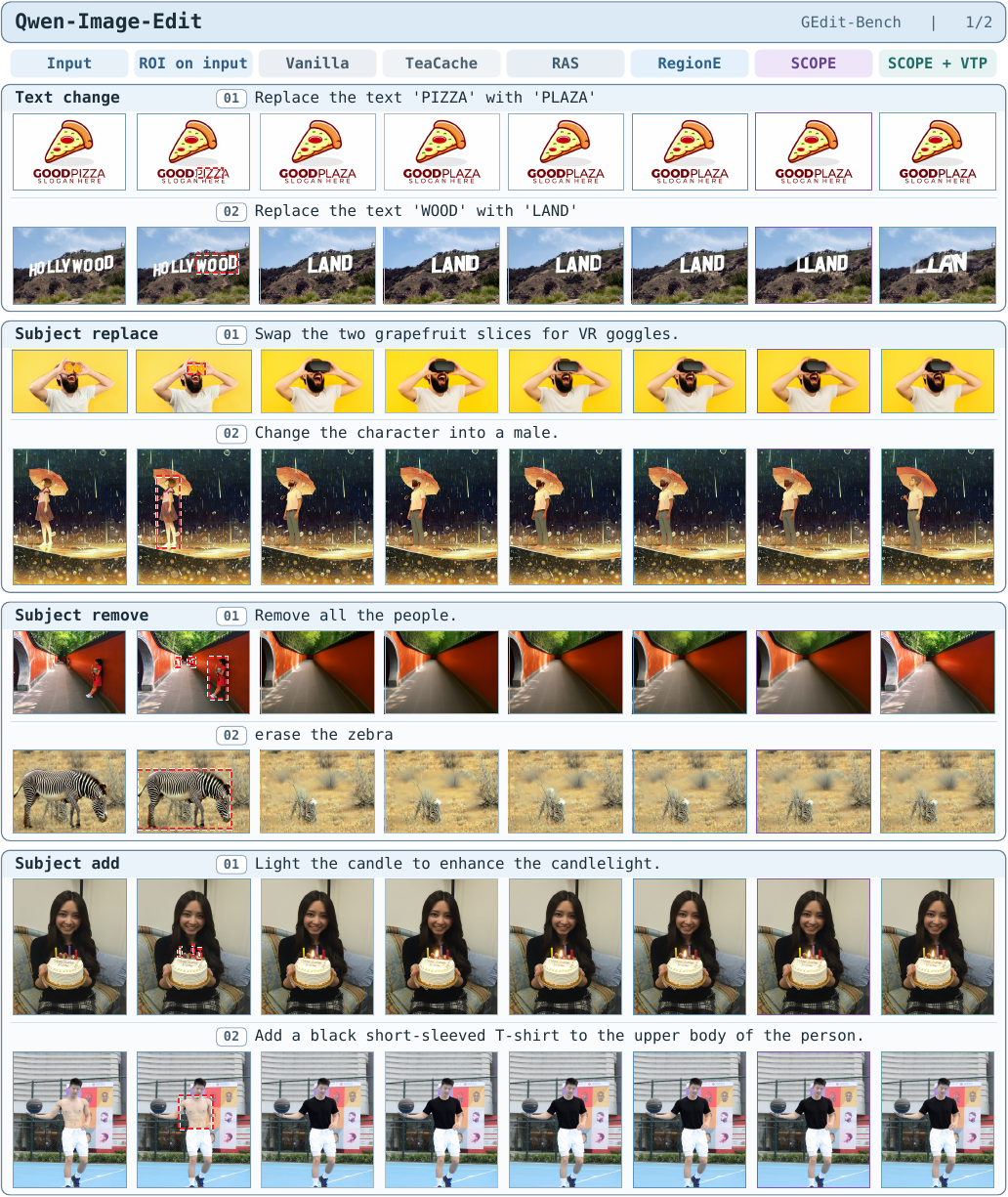}
  \caption{\textbf{Qualitative comparisons on Qwen-Image-Edit.}
  Part~1 uses the same GEdit-Bench pairs and method order as
  Fig.~\ref{fig:qual_step1x}, allowing comparison across editors.
  Red dashes mark the predicted ROI.}
  \label{fig:qual_qwen}
\end{figure*}

\begin{figure*}[p]
  \ContinuedFloat
  \centering
  \includegraphics[page=2,width=\textwidth,height=.925\textheight,keepaspectratio]{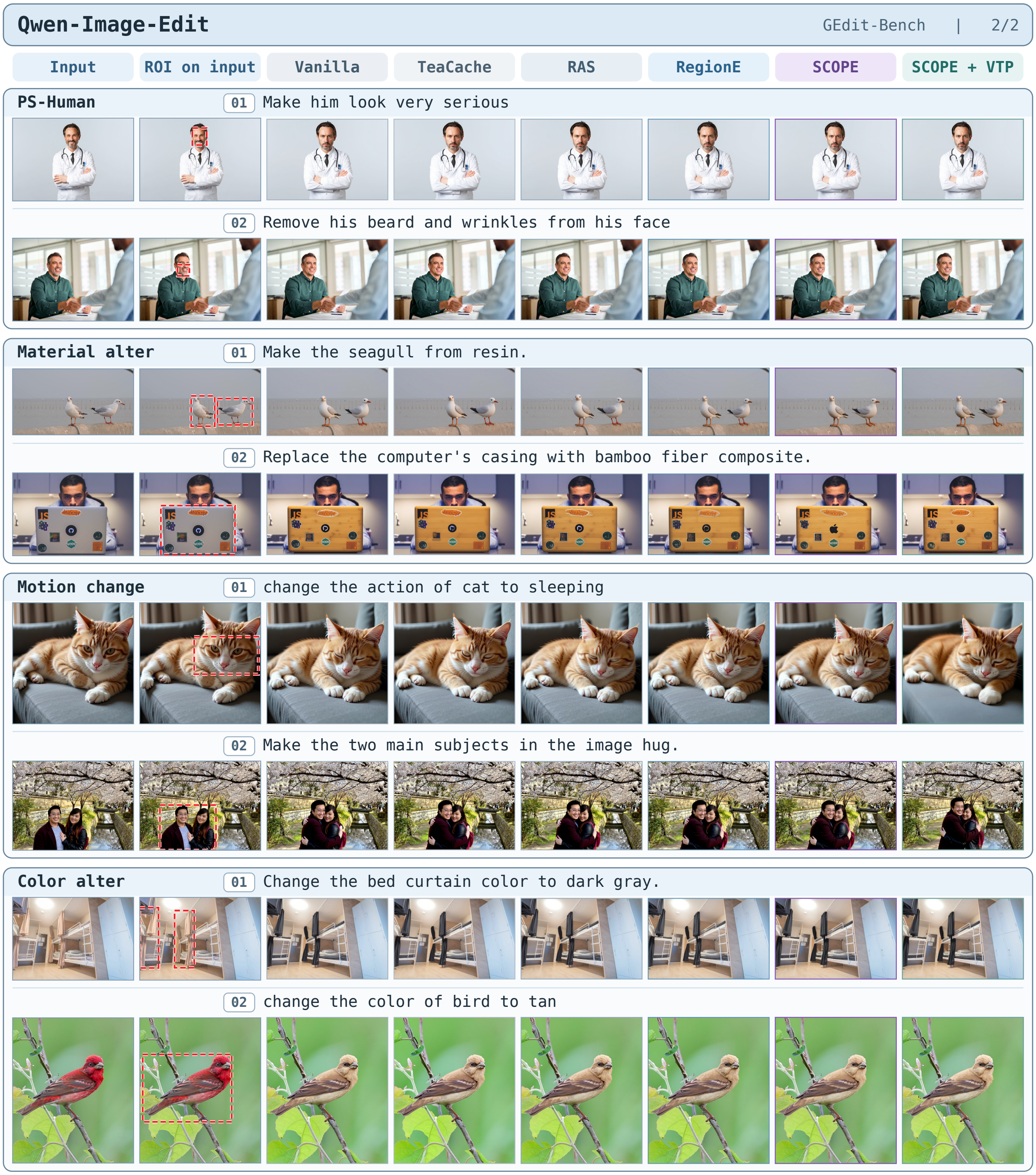}
  \caption[]{\textbf{Qualitative comparisons on Qwen-Image-Edit (continued).}
  Part~2 shows the same human, material, motion, and color edits as the
  second part of Fig.~\ref{fig:qual_step1x}.}
\end{figure*}

\clearpage

\section{Qualitative ROI Localization}
\label{app:qual_roi_planner}

\begin{figure*}[p]
  \centering
  \includegraphics[width=\textwidth,height=.915\textheight,keepaspectratio]
    {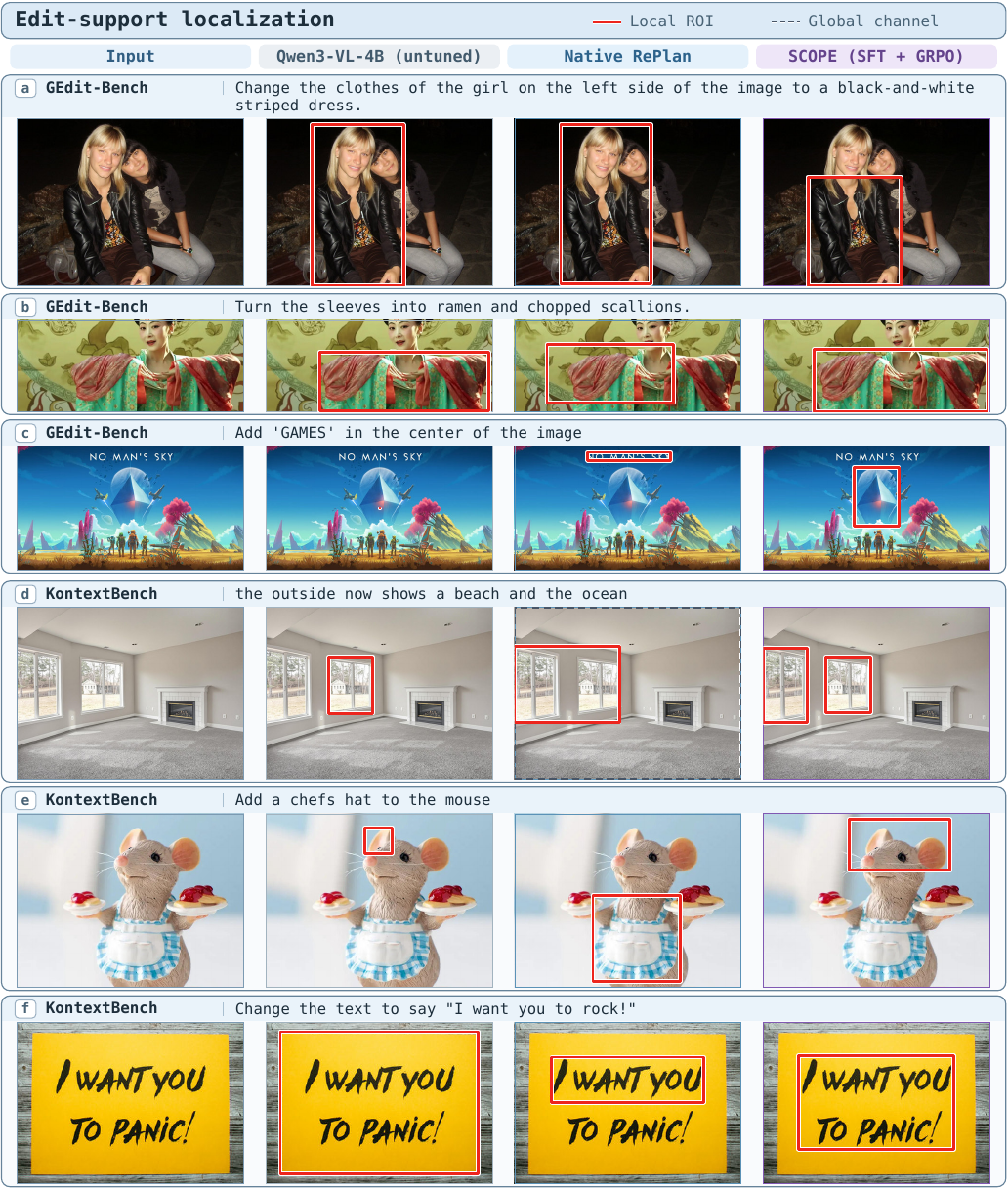}
  \caption{\textbf{Qualitative edit-support localization.}
  (a--c) Selected GEdit-Bench pairs; (d--f) selected KontextBench pairs.
  Red outlines show the saved local boxes. The slate outline in (d)
  marks the full-frame support associated with RePlan's global channel
  in its mixed plan.}
  \label{fig:qual_roi_planner}
\end{figure*}

Fig.~\ref{fig:qual_roi_planner} compares predicted edit support on three
selected GEdit-Bench pairs and three selected KontextBench pairs.
All planners receive the same source image and instruction. Untuned
Qwen3-VL-4B and the SFT+GRPO planner in \method\ use the same compact
box interface; RePlan uses its native planning interface. The figure
shows where each planner proposes to edit before denoising.

\paragraph{GEdit-Bench.}
For the dress request (a), both baselines include the faces in a tall
box around the girl on the left. \method\ starts its box at the
shoulders and focuses on the outfit. For the sleeve request (b),
\method\ and untuned Qwen both span the two sleeves, while RePlan's box
leaves much of the right sleeve outside. The single box still includes
the intervening torso. For the text insertion (c), untuned Qwen returns
a near-point box at the center, while RePlan marks the existing title
at the top. \method\ leaves the title outside and provides a region
that includes the requested center and has room for the new lettering.

\newpage
\paragraph{KontextBench.}
For the beach view (d), untuned Qwen marks only one of the two windows.
RePlan covers both with one rectangle that includes the wall between
them and also returns a global instruction. \method\ boxes the two
window openings separately, leaving the intervening wall outside.
For the hat insertion (e), untuned Qwen marks a small patch near one
ear and RePlan primarily marks the torso and apron. \method\ includes
the head and the space above it where a hat would go. For the sign
(f), untuned Qwen boxes almost the entire card, whereas RePlan marks
only the first line and misses the line containing the word that
needs to change. \method\ covers both lines more tightly than the
whole-card box.

These cases illustrate two properties relevant to regional execution:
covering the required components and limiting support on unrelated
content. The quantitative comparison is the separate held-out
evaluation in main-paper Table~\ref{tab:planner_results}: \method\
achieves 0.732 source-macro union IoU versus 0.485 for untuned
Qwen3-VL-4B and 0.536 for native RePlan. The selected panels show
localization behavior; they do not measure the quality of edited
outputs.

\clearpage

\end{document}